\documentclass[journal]{IEEEtran}

\usepackage{amsmath,amssymb,amsfonts}
\usepackage{graphicx}
\usepackage{booktabs}
\usepackage{multirow}
\usepackage{array}
\usepackage{cite}
\usepackage{xcolor}
\usepackage{hyperref}
\usepackage{microtype}
\usepackage{algorithm}
\usepackage{algpseudocode}
\usepackage{subcaption}

\hypersetup{
    colorlinks=true,
    linkcolor=blue!60!black,
    citecolor=blue!60!black,
    urlcolor=blue!60!black
}

\begin{document}

\title{Epistemically Gated Chrono-Topological Visual Memory for Physical-World Multimodal Reasoning}

\author{Zhenyu Li*, Shuhan Dong, Ruotong Xu, and Jinwei Qiao

% \author{Zhenyu Li,~\IEEEmembership{Member,~IEEE,} Shuhan Dong,~\IEEEmembership{Student Member,~IEEE,} Ruotong Xu,~\IEEEmembership{Student Member,~IEEE,} \\and Jinwei Qiao
% \thanks{This work was supported by the Natural Science Foundation of Shandong Province (ZR2024QF284), the National Natural Science Foundation of China (62403364), the China Postdoctoral Science Foundation (2026T190059). \\\textit{(Corresponding authors: Zhenyu Li)}} % <-this % stops a space
% \thanks{$^{1}$Zhenyu Li is with the National Supercomputing Center of Jinan, also the School of Mechanical Engineering, Qilu University of Technology (Shandong Academy of Sciences), Jinan, China
      %  {\tt\small (lizhenyu@qlu.edu.cn)}
        }%
% \thanks{$^{2}$Shuhan Dong, Ruotong Xu, and Jinwei Qiao are with the School of Mechanical Engineering, Qilu University of Technology (Shandong Academy of Sciences), Jinan, China
 %        {\tt\small (202401203030@stu.qlu.edu.cn; 202401203047@stu.qlu.edu.cn; qjw@qlu.edu.cn)}}%
%        Second Author,~\IEEEmembership{Member,~IEEE,}
%        and Third Author,~\IEEEmembership{Senior Member,~IEEE}%
%\thanks{Manuscript submitted to \textit{IEEE Transactions on Pattern Analysis and Machine Intelligence} (TPAMI).}%
%\thanks{All source code, benchmark annotations (\textsc{ChronoVPR-VQA}), trained Conflict Resolution Gate and LoRA weights, and reproducible evaluation logs across all 17 VPR methods will be publicly released upon acceptance.}}
% }
%\markboth{IEEE TRANSACTIONS ON PATTERN ANALYSIS AND MACHINE INTELLIGENCE}%
%{Beyond Appearance Lookup: Epistemically Gated Chrono-Topological VPR as Spatio-Temporal Memory}

\maketitle

% ==============================================================================
% ABSTRACT
% ==============================================================================
\begin{abstract}
Multimodal Large Language Models (MLLMs) excel at interpreting visible content within isolated images but face an irreducible observational horizon in physical environments when reasoning about occluded objects, out-of-field-of-view (out-of-FoV) surroundings, or multi-year urban evolution. While Visual Place Recognition (VPR) offers a natural retrieval-augmented remedy, our systematic audit across 17 VPR backbones exposes three violated premises in naive top-1 appearance lookup: (i) the \textit{Similarity-Complementarity Paradox}, where appearance-maximizing retrieval returns visually redundant same-heading views ($<1\%$ exact complementary match on out-of-FoV queries); (ii) \textit{Perceptual-Aliasing Poisoning}, where false positives corrupt MLLM cross-attention while zero-shot models fail to interpret uncalibrated geometric cues; and (iii) \textit{Geometric-Semantic Decoupling}, where vision-language encoders (e.g., CLIP) suffer severe localization failure alongside cross-backbone similarity scale shifts. To resolve these tensions, we reformulate VPR into an epistemically gated chrono-topological visual memory comprising: \textbf{Chrono-Topological Sub-Graph Expansion (CTSE)}, decoupling physical place anchoring from intent-guided angular and temporal traversal; a \textbf{Scale-Invariant Neural Visual Conflict Resolution Gate}, verifying cross-view $4\times4$ patch correlations independent of retriever similarity scales; and \textbf{Conflict-Aware LoRA Calibration}, physically suppressing unreliable retrievals while aligning multimodal reasoning. Evaluated on \textbf{CHRONOVPR-VQA}---our strictly blind-filtered benchmark of 30,113 places across six datasets---our plug-and-play framework yields $+25.59\%$ to $+27.18\%$ universal gains over naive VPR+MLLM across 17 methods (2016--2025), peaking at $73.75\%$ accuracy with MegaLoc (within $2.05\%$ of the oracle ceiling). Crucially, we uncover an \textit{Epistemic Compensation Law} ($r=-0.95$), compressing a $44.29$-point retrieval Recall@1 spread into $2.59$ points of downstream VQA variance and halving degradation under $80\%$ aliasing corruption. Code and benchmark resources are available at \textcolor{red}{\url{https://github.com/CV4RA/ChronoVPR-VQA}}.
\end{abstract}


% ==============================================================================
% SECTION I: INTRODUCTION
% ==============================================================================
\section{Introduction}
\label{sec:intro}

\begin{figure}
    \centering
    \includegraphics[width=1.0\linewidth]{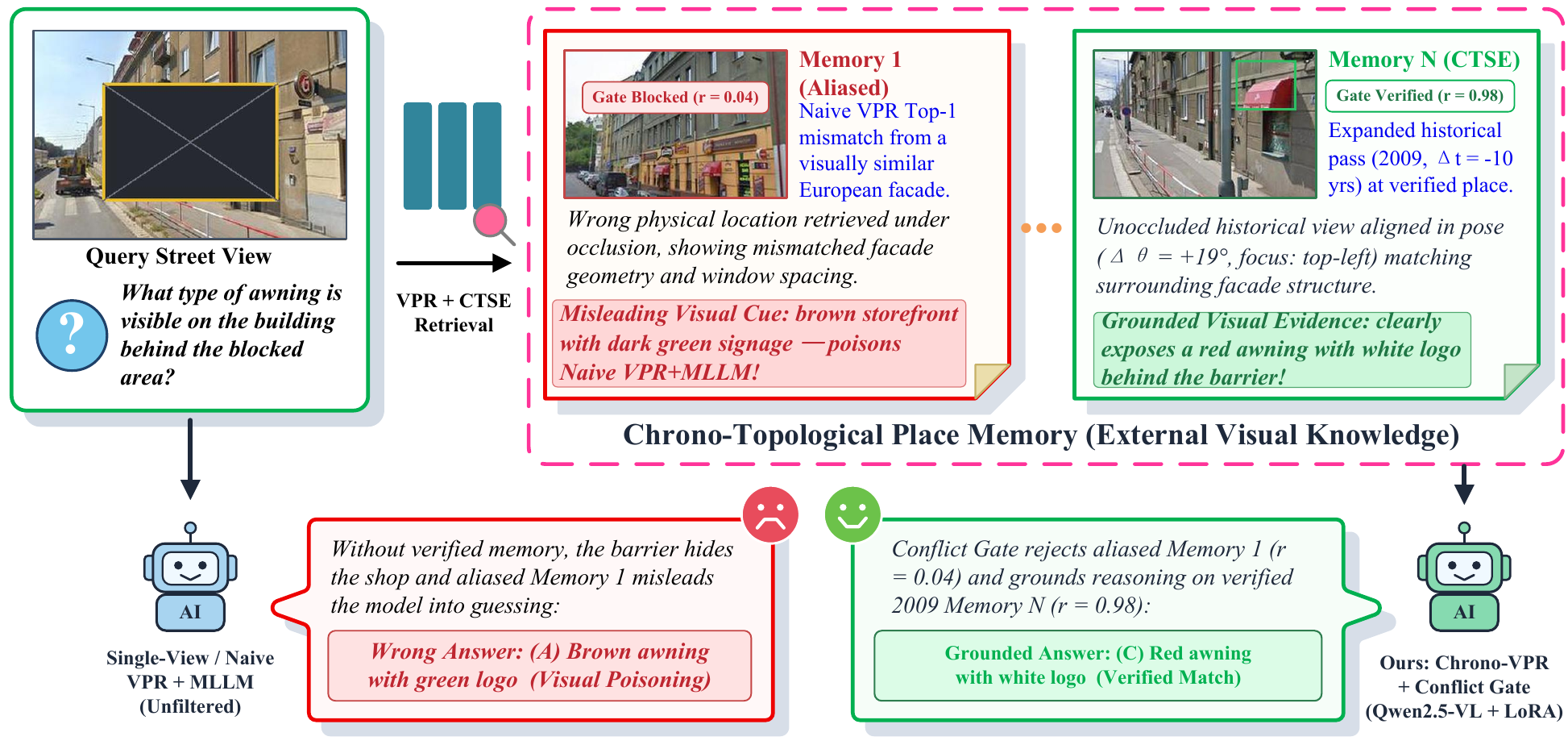}
    \caption{Motivating example from ChronoVPR-VQA. For an occluded 2019 query asking about a barrier-hidden awning, naive VPR retrieves an aliased European facade (Memory~1, $r{=}0.04$), poisoning an unfiltered MLLM into hallucinating a brown-and-green awning. Conversely, \textbf{CTSE} retrieves an unoccluded 2009 pass (Memory~N, $r{=}0.98$) while our \textbf{Conflict Gate} rejects the aliased distractor ($r{=}0.04$), enabling LoRA-calibrated reasoning to recover the exact red awning with a white logo.}
    \label{fig:1}
\end{figure}

\IEEEPARstart{H}{uman} spatial reasoning rarely operates on an isolated retinal frame. When standing in front of a construction barrier obscuring a street-level shop, anticipating what lies around a $90^\circ$ corner, or assessing how a neighborhood facade evolved over a decade, humans anchor their immediate visual perception onto a persistent \emph{chrono-topological memory} of the physical location, mentally recalling unoccluded passes, adjacent headings, or historical appearances. Contemporary Multimodal Large Language Models (MLLMs)~\cite{li2023blip2,liu2023llava,bai2025qwen25vl}, by contrast, remain fundamentally \emph{stateless single-view observers}. Regardless of parameter count or pre-training scale, any MLLM conditioned solely on a single street-view observation faces an irreducible \emph{observational horizon}: visual facts that are physically occluded, outside the camera frustum, or temporally displaced cannot be deduced without external place-grounded visual memory. As illustrated in Fig.~\ref{fig:1}, when an occlusion barrier conceals a queried storefront in a 2019 street-view observation, naive appearance-based VPR is easily misled by a perceptually aliased facade (Memory~1, $r{=}0.04$), causing an unfiltered MLLM to hallucinate an incorrect answer; by contrast, our Chrono-Topological Sub-Graph Expansion (CTSE) retrieves the unoccluded 2009 historical memory (Memory~N, $r{=}0.98$) while our Conflict Resolution Gate suppresses the aliased distractor to recover the exact grounded answer.

A seemingly natural engineering remedy is to graft Visual Place Recognition (VPR)~\cite{lowry2016vprsurvey, li2025place, li2026a2gc, 11457675} onto an MLLM in the style of Retrieval-Augmented Generation (RAG)~\cite{lewis2020rag}: retrieve the top-1 database image most similar to the query and pass both frames to the MLLM. Over the past decade, deep VPR has evolved across four distinct technological eras, from classical local aggregation and CNN pooling~\cite{arandjelovic2016netvlad,radenovic2018gem,hausler2021patchnetvlad}, through large-scale classification and feature-mixing CNNs~\cite{berton2022cosplace,ali2022gsvcities,ali2023mixvpr,berton2023eigenplaces}, to Vision Foundation Model (VFM) adapters and optimal-transport aggregators built atop DINOv2~\cite{oquab2024dinov2,keetha2023anyloc,lu2024selavpr,lu2024cricavpr,izquierdo2024salad,ali2024boq,berton2025megaloc}, alongside cross-modal semantic encoders such as CLIP~\cite{radford2021clip}.

\subsection{Re-Examining the True Research Problem: Three Violated Premises}
\label{sec:diagnosis}
A rigorous scientific investigation must resist treating ``VPR + MLLM'' as a surface-level engineering cascade and instead interrogate the \emph{unexamined hidden premises} embedded in naive retrieval-augmented visual reasoning. Our exhaustive empirical diagnosis across six VPR benchmarks and 17 VPR methods reveals that naive VPR+MLLM fails strikingly: even when powered by a state-of-the-art $71.63\%$ Recall@1 retriever (BoQ~\cite{ali2024boq}), naive top-1 retrieval yields only $47.60\%$ accuracy on our 8,047-sample test set, barely $+3.58\%$ above a single-view MLLM ($44.02\%$). We trace this collapse to \textbf{three violated theoretical premises}:

\textbf{The Similarity--Complementarity Paradox.} Standard VPR embeds images into a metric space explicitly optimized so that visually overlapping views lie close together. Yet when a question probes an occluded storefront, a $90^\circ$--$180^\circ$ out-of-FoV landmark, or a decade-old architectural state, the \emph{informationally complementary} memory view is typically \emph{visually divergent} from the query. Maximizing appearance similarity therefore traps naive retrieval into returning redundant same-heading anchors: across \textbf{all 17 VPR methods}, naive top-1 search recovers the exact target-angle out-of-FoV memory view on only \textbf{0.1\% to 0.9\%} of queries (Table~\ref{tab:ctse}), stalling BoQ's out-of-FoV VQA accuracy at $36.60\%$ (vs.\ $35.35\%$ single-view).

\textbf{Perceptual-Aliasing Poisoning \& Uncalibrated Conditioning.} Unlike textual RAG, where an irrelevant paragraph can often be dismissed by an LLM, a VPR false positive induced by \emph{perceptual aliasing} (visually repetitive facades, corridors, or foliage from a completely different street) injects plausible yet geographically false visual tokens directly into the MLLM's cross-attention, actively poisoning predictions. Worse, as our ablation study (Table~\ref{tab:ablation}) reveals, naively appending structured pose/year metadata and gate decisions to an \emph{uncalibrated} zero-shot MLLM actually dips accuracy slightly ($55.37\% \to 53.09\%$). Epistemic gating and multimodal reasoning must therefore be \emph{jointly calibrated}.

\textbf{Geometric--Semantic Decoupling \& Retriever Scale Shift.} Intuitive wisdom suggests that vision-language encoders (CLIP~\cite{radford2021clip}) should naturally align best with downstream VQA, and that raw cosine similarity scores can threshold retrieval reliability. Our 17-method audit disproves both: CLIP-ViT-B/32 and CLIP-ViT-L/14 obtain the \emph{lowest} place Recall@1 ($27.34\%$ and $33.69\%$) because global semantic alignment erodes fine-grained geometric discriminability; meanwhile, raw top-1 similarity medians vary across more than an order of magnitude from $0.054$ (Patch-NetVLAD) and $0.250$ (NetVLAD) to $0.893$ (CLIP-ViT-L/14), making any similarity-dependent verifier brittle across backbones (Fig.~\ref{fig:6}b).

\subsection{Elevated Core Research Question and Contributions}
Diagnosing these three failures elevates our investigation to a principled theoretical question:
\begin{quote}
\emph{When physical-world visual reasoning requires evidence that is visually absent from the current observation, how can Visual Place Recognition be reformulated from appearance-similarity lookup into an \textbf{epistemically gated chrono-topological visual memory} that jointly resolves the Similarity--Complementarity Paradox, eliminates perceptual-aliasing visual poisoning, and generalizes zero-shot across heterogeneous VPR eras?}
\end{quote}

To answer this question comprehensively, we make four major contributions:
\begin{itemize}
    \item \textbf{Chrono-Topological Memory Formulation \& CTSE:} We formalize the Similarity--Complementarity Paradox over a geo-tagged spatio-temporal place memory graph and introduce \emph{Chrono-Topological Sub-Graph Expansion (CTSE)}, decoupling physical place localization from intent-guided angular ($\Delta\theta$) and temporal ($\Delta t$) sub-graph traversal. Across 17 VPR methods, CTSE boosts exact complementary out-of-FoV memory acquisition from $<0.9\%$ to up to \textbf{98.3\%} at $<0.1\text{ ms}$ latency.
    \item \textbf{Scale-Invariant Neural Visual Conflict Resolution Gate:} We propose a lightweight cross-view geometric verifier built on $4{\times}4$ spatial patch correlation matrices from frozen DINOv2-ViT-B/14 features plus scale-invariant spatio-temporal metadata. Deliberately excluding raw retriever similarity enables a \emph{single frozen gate} (0.8737 validation AUROC) to transfer zero-shot across all 17 VPR methods without retraining, lifting post-gating memory precision by up to $+17.9\%$ on legacy retrievers.
    \item \textbf{Physical Epistemic Suppression \& Conflict-Aware LoRA Calibration:} When reliability falls below $\tau{=}0.45$, our framework physically excludes the corrupted memory image from the MLLM vision encoder to eliminate token-level visual poisoning; when verified, it conditions a Conflict-Aware LoRA-calibrated Qwen2.5-VL-7B reasoner on structured $(\Delta\theta, \Delta t, r, q_{\text{focus}})$ alignment cues.
    \item \textbf{\textsc{ChronoVPR-VQA} Benchmark \& Four-Era 17-Method Empirical Laws:} We construct \textsc{ChronoVPR-VQA} (30,113 blind-filtered unique places across six canonical VPR datasets, with Nordland and SPED held out strictly zero-shot) and execute the largest cross-era VPR-to-VQA benchmark to date across \textbf{17 VPR methods (2016--2025)}. Our framework achieves $+25.59\%$ to $+27.18\%$ universal gains, reaches \textbf{73.75\%} with MegaLoc (within $2.05\%$ of the $75.80\%$ oracle upper bound), halves degradation under $80\%$ aliasing corruption, and uncovers the \emph{Epistemic Compensation Law} ($r = -0.95$).
\end{itemize}

% ==============================================================================
% SECTION II: RELATED WORK
% ==============================================================================
\section{Related Work}
\label{sec:related}

\subsection{Four Technological Eras of Visual Place Recognition}
Visual Place Recognition (VPR) seeks to localize a query image within a geo-referenced database despite severe viewpoint, illumination, weather, occlusion, and seasonal variations~\cite{lowry2016vprsurvey,schubert2024vprtutorial,berton2022benchmark,li2025place}. Early robotic localization established probabilistic bag-of-words appearance matching in FAB-MAP~\cite{cummins2008fabmap} and sequence-level contrast normalization in SeqSLAM~\cite{milford2012seqslam}, explicitly exposing perceptual aliasing across visually repetitive environments. Subsequent deep VPR advances over the past decade partition naturally into four technological eras, all uniformly benchmarked in this study:

\textbf{Era 1: Local Aggregation and Classical CNNs (2016--2021).} Deep VPR replaced hand-crafted SIFT/BoW descriptors with end-to-end differentiable pooling over convolutional feature maps. NetVLAD~\cite{arandjelovic2016netvlad} introduced learnable VLAD residual clustering over VGG-16 descriptors, GeM~\cite{radenovic2018gem} unified average and max pooling via trainable $p$-norms, and SFRS~\cite{ge2020sfrs} refined fine-grained regional supervision for urban localization. To mitigate global-descriptor perceptual aliasing, Patch-NetVLAD~\cite{hausler2021patchnetvlad} established a two-stage paradigm pairing global VLAD retrieval with multi-scale patch spatial verification.

\textbf{Era 2: Large-Scale Classification, Transformers, and Feature-Mixing CNNs (2022--2023).} Scaling geo-tagged training corpora to millions of street-view panoramas enabled compact yet highly discriminative descriptors. CosPlace~\cite{berton2022cosplace} reframed VPR as geographic cell classification on SF-XL with cosine margin losses, while EigenPlaces~\cite{berton2023eigenplaces} enforced multi-viewpoint invariance by clustering diverse camera headings observing identical landmarks. Simultaneously, GSV-Cities~\cite{ali2022gsvcities} catalyzed multi-similarity metric learning for Conv-AP~\cite{ali2022gsvcities} and MixVPR~\cite{ali2023mixvpr}, which replaced spatial pooling with holistic isotropic MLP feature mixing, alongside early attention-based architectures such as TransVPR~\cite{wang2022transvpr} and unified retrieval-and-reranking transformers such as R2Former~\cite{zhu2023r2former}.

\textbf{Era 3: Vision Foundation Models / DINOv2 (2023--2025).} Self-supervised Vision Transformers such as DINOv2~\cite{oquab2024dinov2} transformed VPR by providing illumination-invariant, semantically grounded dense patch tokens. AnyLoc~\cite{keetha2023anyloc} demonstrated zero-shot universal VPR via VLAD aggregation over frozen DINOv2 value-facet tokens. Subsequent end-to-end methods adapted DINOv2 directly: SelaVPR~\cite{lu2024selavpr} injected lightweight global and local adapters for fast $61{\times}61$ dense mutual-nearest-neighbor reranking; CricaVPR~\cite{lu2024cricavpr} modeled cross-image correlations over multi-scale pooled tokens; SALAD~\cite{izquierdo2024salad} formulated feature assignment as Sinkhorn optimal transport with an explicit dustbin cluster; BoQ~\cite{ali2024boq} aggregated patch tokens through learnable cross-attention queries; A2GC~\cite{li2026a2gc} introduced asymmetric aggregation with explicit geometric constraints; and MegaLoc~\cite{berton2025megaloc} unified diverse urban, landmark, and aerial corpora into a single foundation VPR model.

\textbf{Era 4: Cross-Modal, Adverse-Condition, and Knowledge-Distilled Localization.} Vision-language encoders such as CLIP~\cite{radford2021clip} align images with natural language and are widely adopted as generic multimodal retrievers, yet our 17-method audit quantifies their acute vulnerability to geometric place aliasing on long-term urban and seasonal benchmarks. Beyond purely visual encoders, recent studies explore soft-hard feature distillation for compact all-day VPR~\cite{10759546}, depth-guided restoration for rain-robust localization~\cite{11457675}, and text-to-point-cloud cross-modal place recognition via vehicle--scene interaction and attention-Mamba mechanisms~\cite{11456443,11246747}. Across all four eras, however, VPR remains cast as appearance-similarity maximization: retrieving the view closest in appearance to $I_q$ inherently triggers the Similarity--Complementarity Paradox whenever downstream reasoning requires occluded, out-of-FoV, or historical evidence.

\begin{figure*}[t]
    \centering
    \includegraphics[width=\textwidth]{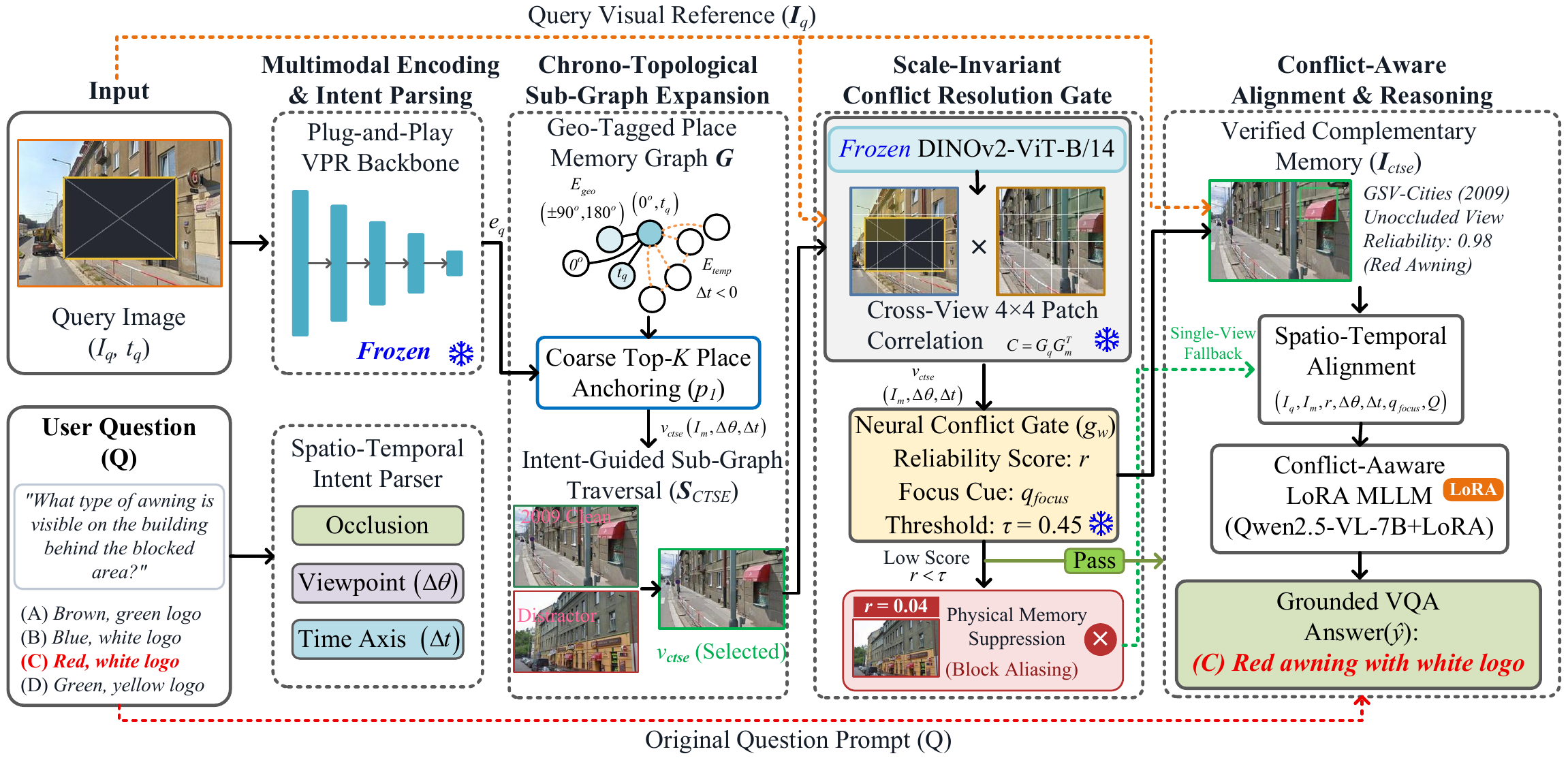}
    \caption{Overview of our epistemically gated Chrono-Topological VPR-VQA framework. Stage~1 extracts plug-and-play VPR visual embeddings alongside structured spatio-temporal question intent; Stage~2 anchors the physical place node over a geo-tagged place memory graph and applies Chrono-Topological Sub-Graph Expansion (CTSE) to retrieve complementary viewpoints or historical captures; Stage~3 performs fine-grained cross-view spatial correlation via our scale-invariant Conflict Resolution Gate, physically suppressing perceptual-aliasing mismatches; and Stage~4 aligns the verified memory view, query view, and spatio-temporal pose/year cues inside a Conflict-Aware LoRA-calibrated Multimodal LLM.}
    \label{fig:2}
\end{figure*}

\subsection{Geometric Verification, Calibration, and Selective Prediction}
To suppress perceptual aliasing after global retrieval, two-stage VPR pipelines routinely apply local geometric verification using learned keypoint matchers such as SuperGlue~\cite{sarlin2020superglue}, detector-free dense transformers such as LoFTR~\cite{sun2021loftr}, or lightweight adaptive matchers such as LightGlue~\cite{lindenberger2023lightglue}, as well as integrated local rerankers in Patch-NetVLAD~\cite{hausler2021patchnetvlad}, TransVPR~\cite{wang2022transvpr}, R2Former~\cite{zhu2023r2former}, and SelaVPR~\cite{lu2024selavpr}. Although geometric matching improves top-$K$ ordering, dense correspondence estimation across candidate pools incurs substantial computational and memory overhead and still outputs uncalibrated inlier counts or backbone-specific similarity scores whose numerical scales drift widely across retrievers.

Orthogonally, machine learning literature on uncertainty quantification demonstrates that modern neural networks are frequently miscalibrated and require post-hoc calibration such as temperature scaling~\cite{guo2017calibration}, while selective prediction formalizes abstention via risk--coverage trade-offs~\cite{geifman2017selective}. Crucially, when VPR feeds an external image into a downstream MLLM, unverified false positives do not merely reduce localization recall, but they inject misleading visual tokens directly into multimodal cross-attention. Bridging geometric verification and selective prediction, our Scale-Invariant Conflict Resolution Gate deliberately discards raw retriever similarities and evaluates cross-view $4{\times}4$ frozen-DINOv2 patch correlations alongside spatio-temporal metadata, enabling a single frozen verifier to transfer zero-shot across all 17 VPR backbones while physically suppressing unreliable memories below a Bayes-grounded threshold.

\subsection{Multimodal LLMs, Multimodal RAG, and Spatio-Temporal Visual Reasoning}
Recent Multimodal Large Language Models (MLLMs)~\cite{li2023blip2,liu2023llava,bai2025qwen25vl,Yu_2026_CVPR} unify high-resolution vision encoders with instruction-tuned language backbones, achieving impressive single-image perception. Parallel advances have improved training-free localization of fine-grained small visual details~\cite{ICLR2025_aaa0ac42}, unified segmentation and grounded understanding across images and videos~\cite{11640960}, expanded complex video-language reasoning benchmarks~\cite{11731523}, and strengthened deliberate multi-step inference through reasoning-oriented post-training~\cite{11640952}. Nevertheless, even state-of-the-art MLLMs remain constrained by the physical visibility boundary of the input frame when queried about occluded storefronts, out-of-FoV street geometry, or multi-year historical states.

To overcome parametric knowledge limits, outside-knowledge VQA benchmarks such as OK-VQA~\cite{marino2019okvqa} motivated extending textual Retrieval-Augmented Generation (RAG)~\cite{lewis2020rag} to multimodal memories, including MuRAG~\cite{chen2022murag} and REVEAL~\cite{hu2023reveal}, while Self-RAG~\cite{asai2024selfrag} introduced critique-driven adaptive retrieval in pure text. However, existing multimodal RAG frameworks predominantly target encyclopedic web knowledge where semantic similarity aligns with answer relevance, rather than physical-world street scenes where complementary evidence is visually divergent. Conversely, embodied spatial reasoning benchmarks such as ScanQA~\cite{azuma2022scanqa} and SQA3D~\cite{ma2023sqa3d} assume pre-reconstructed indoor 3D point clouds, street-view navigation benchmarks such as TOUCHDOWN~\cite{chen2019touchdown} focus on step-by-step route following over static panoramas, and language-guided vehicle relocalization~\cite{11804511} targets continuous pose trajectories. In contrast, our Chrono-Topological VPR-VQA formulation indexes external physical memory along both 3D topological headings and longitudinal multi-year passes, decoupling place anchoring from intent-guided sub-graph expansion while guarding multimodal reasoning against perceptual-aliasing poisoning through physical epistemic suppression and Conflict-Aware LoRA calibration.

% ==============================================================================
% SECTION III: PROBLEM FORMULATION & THEORETICAL ANALYSIS
% ==============================================================================
\section{Problem Formulation and Theoretical Analysis}
\label{sec:formulation}

\subsection{Geo-Tagged Chrono-Topological Place Memory Graph}
We formalize a geo-referenced street-view repository as a \emph{Chrono-Topological Place Memory Graph} $\mathcal{G} = (\mathcal{V}, \mathcal{E}_{\text{geo}}, \mathcal{E}_{\text{temp}})$. Each node $v \in \mathcal{V}$ represents a stored observation $v = (I_v, p_v, \theta_v, t_v)$ consisting of street-view image $I_v$, physical place identity $p_v \in \mathcal{P}$, camera heading $\theta_v \in [0^\circ, 360^\circ)$, and capture year $t_v \in \mathbb{Z}$. Co-located nodes ($p_u = p_v$) are connected by directed spatial edges $(u, v) \in \mathcal{E}_{\text{geo}}$ carrying relative camera yaw $\Delta\theta_{u \to v} = (\theta_v - \theta_u + 180^\circ) \bmod 360^\circ - 180^\circ$, and/or temporal edges $(u, v) \in \mathcal{E}_{\text{temp}}$ carrying temporal displacement $\Delta t_{u \to v} = t_v - t_u$.

Given an online query $(I_q, Q, t_q)$ captured at unknown physical place $p^\star \in \mathcal{P}$ and year $t_q$ (without requiring a query-side compass heading sensor at test time), the goal of \textbf{Chrono-Topological VPR-VQA} is to infer the grounded answer $y^\star \in \mathcal{Y}$ across three complementary physical-horizon modalities:
\begin{itemize}
    \item \textbf{Task A (Occlusion Recovery):} A foreground barrier conceals the queried object in $I_q$; resolving $Q$ requires an unoccluded historical view at $(p^\star, \Delta\theta \approx 0^\circ, \Delta t < 0)$.
    \item \textbf{Task B (Out-of-FoV Topological Reasoning):} $Q$ queries architectural features visible only after an ego-centric rotation ($\Delta\theta \in \{\pm 90^\circ, 180^\circ\}$) or adjacent step along $\mathcal{E}_{\text{geo}}$.
    \item \textbf{Task C (Longitudinal Temporal Evolution):} $Q$ probes multi-year architectural, seasonal, or weather-induced changes between $t_q$ and a contrasting historical capture along $\mathcal{E}_{\text{temp}}$.
\end{itemize}

\subsection{Formalizing the Similarity--Complementarity Paradox}
Let $\phi: \mathcal{I} \to \mathbb{S}^{d-1}$ be an $L_2$-normalized VPR encoder. Naive appearance lookup selects:
\begin{equation}
    v_{\text{naive}} = \arg\max_{v \in \mathcal{V}} \langle \phi(I_q), \phi(I_v) \rangle.
    \label{eq:naive_vpr}
\end{equation}
Let $\mathcal{I}(y^\star; I_v \mid I_q, Q)$ denote the conditional mutual information contributed by database image $I_v$ toward $y^\star$ given $(I_q, Q)$. Whenever the ground-truth place sub-graph $\mathcal{N}_{\mathcal{G}}(p^\star)$ contains both a same-heading anchor $v_{\text{anc}}$ ($\Delta\theta \approx 0^\circ$) and a complementary target view $v_{\text{comp}}$ (e.g., $\Delta\theta = \pm 90^\circ$ or $180^\circ$), standard VPR representations satisfy:
\begin{equation}
    \langle \phi(I_q), \phi(I_{v_{\text{anc}}}) \rangle \gg \langle \phi(I_q), \phi(I_{v_{\text{comp}}}) \rangle,
\end{equation}
while conditional reasoning utility is strictly inverted:
\begin{equation}
    \mathcal{I}(y^\star; I_{v_{\text{anc}}} \mid I_q, Q) \approx 0 \ll \mathcal{I}(y^\star; I_{v_{\text{comp}}} \mid I_q, Q).
\end{equation}
Consequently, improving appearance similarity alone cannot solve out-of-FoV or contrasting-year reasoning so long as retrieval terminates at Eq.~\eqref{eq:naive_vpr}.

\subsection{Epistemic Risk Decomposition of Perceptual Aliasing}
Suppose place localization succeeds with probability $1 - \epsilon = \text{R@1}$ and suffers perceptual aliasing ($p_{\hat{v}} \neq p^\star$) with probability $\epsilon$. Let $a_{\text{hit}}$, $a_{\text{alias}}$, and $a_{\text{sv}}$ denote the expected VQA accuracies given a verified complementary memory, an aliased false-positive memory, and single-view fallback, respectively, where visual poisoning implies $a_{\text{alias}} < a_{\text{sv}} < a_{\text{hit}}$. An unfiltered cascade achieves:
\begin{equation}
    \mathcal{A}_{\text{unfiltered}} = (1 - \epsilon)\, a_{\text{hit}} + \epsilon\, a_{\text{alias}}.
\end{equation}
Introducing an epistemic conflict gate $g_\omega(I_q, I_{\hat{v}}, \mathbf{m}) \in [0, 1]$ with true-positive retention $\text{TPR}(\tau) = \mathbb{P}(g_\omega \ge \tau \mid p_{\hat{v}}{=}p^\star)$ and aliasing rejection $\text{TNR}(\tau) = \mathbb{P}(g_\omega < \tau \mid p_{\hat{v}}{\neq}p^\star)$ that physically suppresses $I_{\hat{v}}$ whenever $g_\omega < \tau$ yields (under class-conditional accuracy homogeneity within hit and miss strata):

\begin{equation}
\label{eq:epistemic_risk}
\begin{aligned}
\mathcal{A}_{\text{gated}} ={}&
(1-\epsilon)\bigl[
\text{TPR}\,a_{\text{hit}}\\
&\qquad +(1-\text{TPR})\,a_{\text{sv}}
\bigr]\\
&+\epsilon\bigl[
\text{TNR}\,a_{\text{sv}}\\
&\qquad +(1-\text{TNR})\,a_{\text{alias}}
\bigr].
\end{aligned}
\end{equation}

Comparing $\mathcal{A}_{\text{gated}} > \mathcal{A}_{\text{unfiltered}}$ yields the \textbf{Epistemic Gating Dominance Condition}:
\begin{equation}
    \frac{\epsilon}{1 - \epsilon}\,\text{TNR}(\tau)\,(a_{\text{sv}} - a_{\text{alias}}) > \big(1 - \text{TPR}(\tau)\big)\,(a_{\text{hit}} - a_{\text{sv}}).
    \label{eq:gate_dominance}
\end{equation}
Eq.~\eqref{eq:gate_dominance} makes two falsifiable predictions confirmed empirically in Section~\ref{sec:experiments}: (1)~as retrieval corruption $\epsilon$ rises (from Era-3 VFMs to Era-1 CNNs or injected noise), the net gain of epistemic gating expands monotonically; and (2)~to act as a universal plug-and-play equalizer across heterogeneous VPR backbones, $g_\omega$ must remain invariant to raw retriever similarity scales. In Appendix~A, we further prove that our paradox upper bound extends to a distribution-free one-sided Cantelli inequality requiring only finite variance (relaxing sub-Gaussianity), and that relative to the optimally recalibrated score posterior $q^\star(r) = \mathbb{P}(p_{\hat{v}}{=}p^\star \mid g_\omega{=}r)$ with Expected Calibration Error $\text{ECE}$, thresholding $g_\omega$ at $\tau^\star = (a_{\text{sv}} - a_{\text{alias}})/(a_{\text{hit}} - a_{\text{alias}})$ incurs calibration regret bounded strictly by $(a_{\text{hit}} - a_{\text{alias}})\,\text{ECE}$ (Theorem~S2-bis), while conservative OOD under-confidence remains fail-safe (Appendix~C).

% ==============================================================================
% SECTION IV: METHODOLOGY
% ==============================================================================
\section{Methodology}
\label{sec:method}

Our four-stage architecture (Fig.~\ref{fig:2} and Algorithm~\ref{alg:pipeline}) leaves the VPR encoder completely frozen and plug-and-play.

\subsection{Stage 1: Plug-and-Play Encoding \& Spatio-Temporal Intent Parsing}
Any frozen VPR model $\phi$ encodes $I_q$ into $\mathbf{e}_q = \phi(I_q) \in \mathbb{S}^{d-1}$. In parallel, our lightweight \emph{Spatio-Temporal Question Intent Parser} maps $Q$ to $\psi(Q) = (\kappa, \Delta\theta^\star, t^\star)$, classifying the visual-horizon modality $\kappa \in \{\text{occ}, \text{fov}, \text{temp}\}$, extracting directional turns (e.g., ``turn right $90^\circ$'' $\mapsto +90^\circ$, ``behind you'' $\mapsto 180^\circ$), and parsing explicit target historical years $t^\star$. On our 8,047 test queries, $\psi(Q)$ attains \textbf{97.04\%} overall intent classification accuracy ($100.00\%$ on Occlusion, $99.74\%$ on Out-of-FoV, and $88.80\%$ on Temporal Evolution) in $<0.05\text{ ms}$ per query.

\subsection{Stage 2: Chrono-Topological Sub-Graph Expansion (CTSE)}
To dissolve the Similarity--Complementarity Paradox, CTSE separates \emph{where} localization from \emph{which} memory selection. First, FAISS exact inner-product search retrieves top-$K$ database candidates $\{(v_k, s_k)\}_{k=1}^K$ ($K{=}1$ for single-stage global encoders, and official candidate pools $K{=}20$ for Patch-NetVLAD and $K{=}100$ for SelaVPR two-stage local reranking; top-$10$ candidates are logged for Recall@5/10 diagnostics), anchoring physical place identity $p_1 = p_{v_1}$. Second, CTSE expands the entire local place sub-graph $\mathcal{N}_{\mathcal{G}}(p_1) = \{v \in \mathcal{V} : p_v = p_1\}$ and selects $v_{\text{ctse}} = \arg\max_{v \in \mathcal{N}_{\mathcal{G}}(p_1)} S_{\text{CTSE}}(v; \psi(Q))$ via:

\begin{equation}
\label{eq:ctse}
\small
S_{\text{CTSE}}(v; \psi(Q)) =
\begin{cases}
\begin{aligned}
&-\left|(\Delta\theta_v-\Delta\theta^\star+180^\circ)\right.\\
&\qquad\left.\bmod 360^\circ-180^\circ\right|\\
&\quad+\lambda_c \mathbb{I}_c(v),
\end{aligned}
& \kappa = \text{fov}, \\[3pt]
-\big|t_v-t^\star\big|+\lambda_t\mathbb{I}_c(v),
& \kappa = \text{temp},\; t^\star\neq\emptyset, \\[3pt]
\big|t_q-t_v\big|+\lambda_t\mathbb{I}_c(v),
& \kappa = \text{temp},\; t^\star=\emptyset, \\[3pt]
\lambda_c\mathbb{I}_c(v),
& \kappa = \text{occ}.
\end{cases}
\end{equation}

\begin{figure}[t]
    \centering
    \includegraphics[width=1.0\columnwidth]{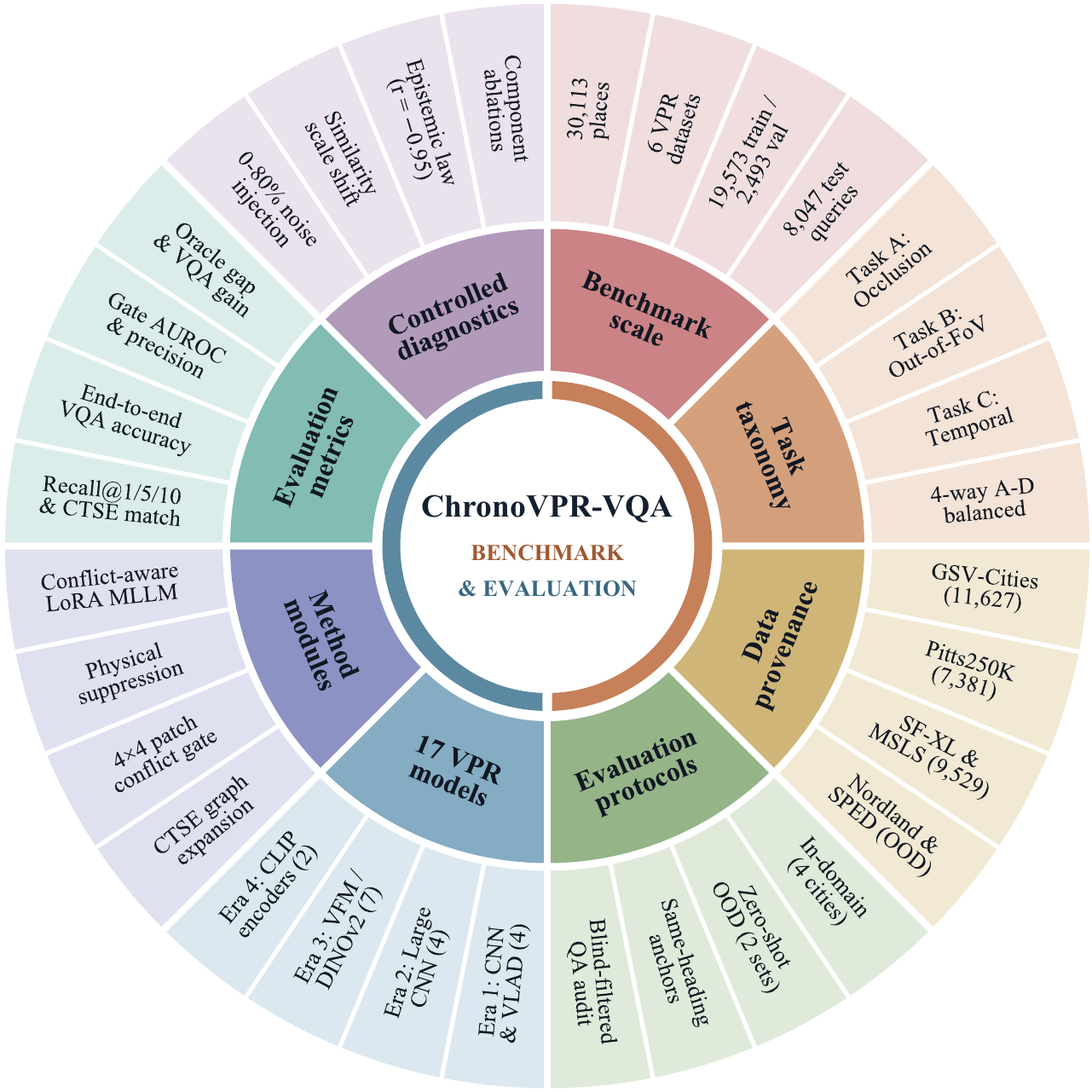}
    \caption{Taxonomy of the \textsc{ChronoVPR-VQA} benchmark and evaluation suite. The warm right hemisphere summarizes benchmark scale, three physical-horizon reasoning tasks, six canonical VPR sources, and blind-filtered evaluation protocols; the cool left hemisphere details the 17 VPR backbones across four eras (2016--2025), our four framework modules, evaluation metrics, and controlled diagnostic audits.}
    \label{fig:3}
\end{figure}

where $\Delta\theta_v \triangleq \Delta\theta_{v_1 \to v} \in [-180^\circ, 180^\circ)$ denotes the heading offset of candidate node $v$ relative to the top-1 anchor $v_1$, and $\mathbb{I}_c(v) = \mathbb{I}[v \neq v_1 \wedge (|t_v - t_{v_1}| \ge 1 \vee |\Delta\theta_v| \ge 15^\circ)] \in \{0, 1\}$ prioritizes complementary historical or multi-angle passes over same-pass anchors with non-redundancy weights $\lambda_c = 10.0$ (equivalent to a $10^\circ$ angular preference margin) and $\lambda_t = 5.0$ ($5$-year temporal preference margin); ties among equal-$S_{\text{CTSE}}$ nodes (e.g., multiple unoccluded historical passes under $\kappa{=}\text{occ}$) are broken deterministically by temporal separation $|t_q - t_v|$ and inner-product similarity $\langle \phi(I_q), \phi(I_v) \rangle$.

\textbf{Anchoring Preconditions and Metadata Scope.} CTSE requires standard mapping metadata---location clustering (equivalent to a $25\text{ m}$ GPS radius), compass yaw $\theta_v$, and capture order/year $t_v$---which are logged automatically by onboard sensors in Google Street View, Mapillary, and autonomous-driving HD maps without manual annotation. As audited in Appendix~B, CTSE tolerates realistic compass jitter up to $\sigma_\theta{=}20^\circ$ ($96.9\%$ Out-of-FoV recovery) and requires only coarse binary older/newer ordering on temporal queries ($86.4\%$ preserved). Because Stage~2 anchors on $p_1$, wrong-anchor expansions ($p_1{\neq}p^\star$) are explicitly safeguarded by Stage~3's Conflict Gate (intercepting $54.7\%$--$54.9\%$ in Eras~1/4), forming an indivisible retrieve--expand--verify loop.

\subsection{Stage 3: Scale-Invariant Neural Visual Conflict Resolution Gate}
Because raw top-1 VPR cosine similarities exhibit severe cross-backbone distribution shifts (median $0.054$ on Patch-NetVLAD vs.\ $0.893$ on CLIP-ViT-L/14; Fig.~\ref{fig:6}b), thresholding raw similarity degrades markedly under plug-and-play swapping. Our \emph{Spatio-Temporal Conflict Gate} $g_\omega(I_q, I_m, \mathbf{m})$ therefore operates purely on retriever-agnostic geometric correspondences.

Using a frozen DINOv2-ViT-B/14~\cite{oquab2024dinov2} encoder at $224{\times}224$, we extract $L_2$-normalized global tokens $\mathbf{c}_q, \mathbf{c}_m \in \mathbb{R}^{768}$ and average-pool the $16{\times}16$ patch map into row-wise $L_2$-normalized $4{\times}4$ spatial grids $\mathbf{G}_q, \mathbf{G}_m \in \mathbb{R}^{16\times 768}$. We compute the dense cross-view spatial cosine correlation matrix:
\begin{equation}
    \mathbf{C} = \mathbf{G}_q \mathbf{G}_m^\top \in [-1, 1]^{16 \times 16}, \qquad \mathbf{d}_{\text{diag}} = \operatorname{diag}(\mathbf{C}) \in \mathbb{R}^{16}.
    \label{eq:corr}
\end{equation}
From $\mathbf{C}$, we extract four shift- and occlusion-aware geometric invariants: (1)~mean best-match row similarity $\mu_{\max} = \frac{1}{16}\sum_{i=1}^{16}\max_j C_{ij}$; (2)~peak landmark similarity $\max_{i,j} C_{ij}$; (3)~peripheral border alignment $\mu_{\text{periph}}$ across the 12 outer grid cells (preserving strong signal even when a central barrier blocks the storefront); and (4)~central alignment $\mu_{\text{center}}$ across the 4 interior cells. These are concatenated with scale-invariant spatio-temporal metadata $\mathbf{m} = [0, \sin(\Delta\theta), \cos(\Delta\theta), \operatorname{clip}(\Delta t / 15, -1, 1), \mathbf{e}_\kappa] \in \mathbb{R}^7$ (where $\Delta\theta = \Delta\theta_{v_1 \to v_{\text{ctse}}}$, $\Delta t = t_{v_{\text{ctse}}} - t_q$, $\mathbf{e}_\kappa \in \{0,1\}^3$ is the one-hot modality encoding, and slot $0$ explicitly zeros raw VPR similarity) and fused with semantic contrast features $[\mathbf{c}_q \odot \mathbf{c}_m, |\mathbf{c}_q - \mathbf{c}_m|]$ through a two-branch LayerNorm--GELU MLP to emit reliability $r = \sigma(\text{logit}) \in (0, 1)$. Simultaneously, pooling non-negative spatial divergence $\boldsymbol{\delta} = \mathbf{1} - \max_j \mathbf{C}_{\cdot, j} \in [0, 2]^{16}$ over $2{\times}2$ spatial sub-blocks $\mathcal{B}_u$ yields the interpretable \emph{divergence focus quadrant} $q_{\text{focus}} = \arg\max_{u \in \{\text{TL,TR,BL,BR}\}} \frac{1}{4}\sum_{i \in \mathcal{B}_u} \delta_i$.

We train $g_\omega$ once on \textsc{ChronoVPR-VQA}'s training split by pairing ground-truth topological matches ($y{=}1$) against hard perceptual-aliasing negatives ($y{=}0$) mined from top-ranked wrong-place retrievals of EigenPlaces on the training set (AdamW, $\text{lr}{=}8{\times}10^{-4}$, cosine annealing, 15 epochs, class-balanced BCE loss). The resulting checkpoint achieves \textbf{0.8737 validation AUROC} and is kept permanently frozen across all 17 VPR methods.

\begin{algorithm}[t]
\caption{Epistemically Gated Chrono-Topological VPR-VQA}
\label{alg:pipeline}
\begin{algorithmic}[1]
\Require Query $(I_q, Q, t_q)$, Place Memory Graph $\mathcal{G}$, frozen VPR encoder $\phi$, frozen Conflict Gate $g_\omega$, LoRA-calibrated MLLM $\mathcal{M}_\theta$, threshold $\tau = 0.45$
\Ensure Grounded VQA prediction $\hat{y} \in \mathcal{Y}$
\State $\mathbf{e}_q \gets \phi(I_q)$ \Comment{Plug-and-play VPR embedding}
\State $(\kappa, \Delta\theta^\star, t^\star) \gets \psi(Q)$ \Comment{Spatio-temporal intent parsing}
\State $\{(v_k, s_k)\}_{k=1}^K \gets \text{Search}(\mathcal{G}, \mathbf{e}_q, K)$ \Comment{FAISS + optional rerank}
\State $p_1 \gets p_{v_1}$; \; $\mathcal{N}_{\mathcal{G}}(p_1) \gets \{v \in \mathcal{V} : p_v = p_1\}$
\State $v_{\text{ctse}} \gets \arg\max_{v \in \mathcal{N}_{\mathcal{G}}(p_1)} S_{\text{CTSE}}(v; \kappa, \Delta\theta^\star, t^\star)$ \Comment{Eq.~\eqref{eq:ctse}}
\State $(\mathbf{c}_q, \mathbf{G}_q), (\mathbf{c}_m, \mathbf{G}_m) \gets \text{DINOv2}_{4\times 4}(I_q), \text{DINOv2}_{4\times 4}(I_{v_{\text{ctse}}})$
\State $\mathbf{m} \gets [0, \sin(\Delta\theta), \cos(\Delta\theta), \operatorname{clip}(\Delta t/15, -1, 1), \mathbf{e}_\kappa]$ \Comment{Scale-invariant}
\State $(r, q_{\text{focus}}) \gets g_\omega(\mathbf{c}_q, \mathbf{G}_q, \mathbf{c}_m, \mathbf{G}_m, \mathbf{m})$ \Comment{Conflict Gate}
\If{$r < \tau$}
    \State $\hat{y} \gets \mathcal{M}_\theta(I_q, \text{Prompt}_{\text{sv}}(Q))$ \Comment{Physical memory suppression}
\Else
    \State $\hat{y} \gets \mathcal{M}_\theta(I_q, I_{v_{\text{ctse}}}, \text{Prompt}_{\text{align}}(Q, r, \Delta\theta, \Delta t, q_{\text{focus}}))$
\EndIf
\State \Return $\hat{y}$
\end{algorithmic}
\end{algorithm}
\begin{table}[t]
\centering
\caption{Statistics of \textsc{ChronoVPR-VQA} Across Six VPR Datasets, Splits, and Three Spatio-Temporal Tasks.}
\label{tab:dataset}

\setlength{\tabcolsep}{3.5pt}
\renewcommand{\arraystretch}{1.05}

\resizebox{\columnwidth}{!}{%
\begin{tabular}{lrrrrcc}
\toprule
\textbf{Benchmark} & \textbf{Total} & \textbf{Train} & 
\textbf{Val} & \textbf{Test} & 
\textbf{Primary Shift} & \textbf{Tasks} \\
\midrule
GSV-Cities~\cite{ali2022gsvcities} & 11,627 & 9,331 & 1,148 & 1,148 & Multi-year urban & A, C \\
Pittsburgh250K~\cite{torii2013pitts} & 7,381 & 3,098 & 419 & 3,864 & $360^\circ$ panoramic & A, B \\
SF-XL~\cite{berton2022cosplace} & 5,974 & 4,764 & 605 & 605 & Multi-heading & A, B, C \\
MSLS~\cite{warburg2020msls} & 3,555 & 2,380 & 321 & 854 & City sequences & A, C \\
Nordland~\cite{sunderhauf2013nordland}$^\dagger$ & 1,347 & 0 & 0 & 1,347 & 4-season rail & A, C \\
SPED~\cite{chen2017sped,chen2018sped}$^\dagger$ & 229 & 0 & 0 & 229 & Weather / night & A, C \\
\midrule
\textbf{Total} & \textbf{30,113} & \textbf{19,573} & 
\textbf{2,493} & \textbf{8,047} & 
\textbf{6 Benchmarks} & \textbf{A, B, C} \\
\bottomrule
\end{tabular}%
}

\vspace{2pt}
\parbox{\columnwidth}{\footnotesize
$^\dagger$Strictly held-out zero-shot out-of-domain test benchmarks.
}
\end{table}
% ---- TABLE II: MEGA-TABLE 17x6x3 RETRIEVAL MATRIX ----
\begin{table*}[t]
\centering
\caption{Complete Place Retrieval Matrix Across All 17 VPR Methods (Four Eras, 2016--2025), Six Benchmarks, and Three Reasoning Tasks on \textsc{ChronoVPR-VQA} Test ($N = 8{,}047$, Recall \%). Best Values Per Column Are Highlighted in Bold.}
\label{tab:retrieval_mega}
\setlength{\tabcolsep}{3.5pt}
\begin{tabular}{ll|ccc|cccccc|ccc}
\toprule
\multirow{2}{*}{\textbf{Era}} & \multirow{2}{*}{\textbf{VPR Method}} & \multicolumn{3}{c|}{\textbf{Overall Recall}} & \multicolumn{6}{c|}{\textbf{Per-Benchmark Recall@1}} & \multicolumn{3}{c}{\textbf{Per-Task Recall@1}} \\
\cmidrule(lr){3-5} \cmidrule(lr){6-11} \cmidrule(lr){12-14}
& & R@1 & R@5 & R@10 & GSV & SF-XL & Pitts & MSLS & Nord.$^\dagger$ & SPED$^\dagger$ & Occ. & FoV & Temp. \\
\midrule
\multirow{4}{*}{\shortstack[l]{\textbf{Era 1}\\(2016--21)\\Early CNN}} & ResNet50-Avg~\cite{he2016resnet} & 35.73 & 41.12 & 43.82 & 38.41 & 24.13 & 54.58 & 8.31 & 1.71 & 37.12 & 3.12 & 95.14 & 11.83 \\
 & ResNet50-GeM~\cite{radenovic2018gem} & 37.50 & 43.73 & 46.51 & 40.07 & 27.11 & 54.76 & 13.00 & 3.79 & 50.66 & 5.89 & 95.29 & 14.11 \\
 & NetVLAD~\cite{arandjelovic2016netvlad} & 42.20 & 49.01 & 51.85 & 51.92 & 38.02 & 55.95 & 22.72 & 6.24 & 56.77 & 6.97 & 96.65 & 28.95 \\
 & Patch-NetVLAD~\cite{hausler2021patchnetvlad} & 48.94 & 54.79 & 56.10 & 56.71 & 50.91 & 56.78 & 36.42 & 24.65 & 62.01 & 13.34 & 97.29 & 44.13 \\
\midrule
\multirow{4}{*}{\shortstack[l]{\textbf{Era 2}\\(2022--23)\\Large CNN}} & CosPlace~\cite{berton2022cosplace} & 58.48 & 69.95 & 73.73 & 79.62 & 69.42 & 58.75 & 52.34 & 37.42 & 65.94 & 22.80 & 97.97 & 65.23 \\
 & EigenPlaces~\cite{berton2023eigenplaces} & 59.25 & 69.85 & 73.67 & 81.97 & 71.57 & 58.07 & 55.04 & 39.05 & 67.25 & 23.10 & 98.08 & 67.60 \\
 & Conv-AP~\cite{ali2022gsvcities} & 62.11 & 73.75 & 77.13 & 86.32 & 70.08 & 58.57 & 57.73 & 48.40 & 76.42 & 29.47 & 97.59 & 69.11 \\
 & MixVPR~\cite{ali2023mixvpr} & 63.25 & 74.05 & 77.33 & 88.07 & 71.40 & 58.49 & 57.38 & 53.08 & 79.48 & 27.82 & 97.97 & 75.75 \\
\midrule
\multirow{7}{*}{\shortstack[l]{\textbf{Era 3}\\(2023--25)\\VFM /\\DINOv2}} & DINOv2-ViT-B/14~\cite{oquab2024dinov2} & 45.30 & 54.34 & 58.38 & 61.24 & 44.13 & 57.07 & 28.22 & 5.86 & 65.50 & 15.35 & 96.61 & 27.55 \\
 & AnyLoc~\cite{keetha2023anyloc} & 49.94 & 61.03 & 64.98 & 75.17 & 57.19 & 57.25 & 36.77 & 8.02 & 76.86 & 20.13 & 96.88 & 37.63 \\
 & SelaVPR~\cite{lu2024selavpr} & 66.97 & 78.09 & 80.42 & 85.80 & 69.75 & 58.54 & 70.96 & 67.56 & 89.08 & 36.26 & 97.33 & 77.45 \\
 & CricaVPR~\cite{lu2024cricavpr} & 67.27 & 78.76 & 81.78 & 91.11 & 72.07 & 58.70 & 66.28 & 66.37 & 88.65 & 35.69 & 97.70 & 79.05 \\
 & DINOv2-SALAD~\cite{izquierdo2024salad} & 70.77 & 81.19 & 83.88 & 95.64 & 71.90 & 59.11 & 72.13 & 77.58 & \textbf{94.76} & 40.22 & 97.97 & 85.06 \\
 & BoQ-DINOv2~\cite{ali2024boq} & \textbf{71.63} & \textbf{81.53} & \textbf{84.38} & \textbf{97.21} & \textbf{75.04} & \textbf{59.32} & \textbf{73.89} & \textbf{78.62} & 92.58 & \textbf{41.27} & 98.08 & \textbf{86.57} \\
 & MegaLoc~\cite{berton2025megaloc} & 70.88 & 80.24 & 82.91 & 95.82 & 74.38 & 59.14 & 72.83 & 77.58 & 88.21 & 39.35 & \textbf{98.31} & 86.47 \\
\midrule
\multirow{2}{*}{\shortstack[l]{\textbf{Era 4}\\Multimodal}} & CLIP-ViT-B/32~\cite{radford2021clip} & 27.34 & 36.65 & 40.70 & 32.06 & 16.69 & 39.16 & 6.91 & 2.60 & 54.15 & 2.73 & 70.44 & 11.54 \\
 & CLIP-ViT-L/14~\cite{radford2021clip} & 33.69 & 42.69 & 46.15 & 43.47 & 20.33 & 46.89 & 10.54 & 2.15 & 69.00 & 5.32 & 83.13 & 15.81 \\
\bottomrule
\end{tabular}
\end{table*}
% ---- TABLE III: MAIN COMPARISON ----
\begin{table*}[t]
\centering
\caption{Main End-to-End VQA Comparison on the Full 8,047-Sample \textsc{ChronoVPR-VQA} Test Set Across Six Benchmarks and Three Tasks (Accuracy \%). Nordland and SPED Are Evaluated Strictly Zero-Shot Out-of-Domain (``---'' Denotes Per-Task Sweep Entry Reported in Table~\ref{tab:17vpr}).}
\label{tab:main}
\setlength{\tabcolsep}{5pt}
\begin{tabular}{l|c|cccccc|ccc}
\toprule
\multirow{2}{*}{\textbf{Method}} & \multirow{2}{*}{\textbf{Overall}} & \multicolumn{6}{c|}{\textbf{By VPR Benchmark}} & \multicolumn{3}{c}{\textbf{By Reasoning Task}} \\
\cmidrule(lr){3-8} \cmidrule(lr){9-11}
& & GSV & SF-XL & Pitts250K & MSLS & Nordland$^\dagger$ & SPED$^\dagger$ & Occ. & Out-of-FoV & Temp. \\
\midrule
Single-View MLLM (No VPR) & 44.02 & 53.66 & 54.05 & 38.35 & 48.36 & 45.43 & 40.17 & 43.65 & 35.35 & 55.77 \\
Naive VPR + MLLM (BoQ~\cite{ali2024boq}) & 47.60 & 58.45 & 60.99 & 40.22 & 54.22 & 49.59 & 45.85 & 48.60 & 36.60 & 60.14 \\
Naive VPR + MLLM (MegaLoc~\cite{berton2025megaloc}) & 47.76 & --- & --- & --- & --- & --- & --- & 49.05 & 36.48 & 60.18 \\
\midrule
Ours Zero-Shot (CTSE+Gate, BoQ) & 53.56 & 60.98 & 61.82 & 53.29 & 53.04 & 46.62 & 41.92 & 46.29 & 58.55 & 58.87 \\
Oracle Upper Bound (Zero-Shot) & 57.18 & 62.02 & 64.30 & 58.85 & 55.62 & 48.40 & 43.23 & 50.65 & 62.05 & 61.45 \\
\midrule
\textbf{Ours Full (CTSE+Gate+LoRA, BoQ)} & 73.47 & 76.13 & 77.85 & 76.11 & 70.96 & 64.51 & \textbf{65.94} & 68.46 & 83.13 & 69.11 \\
\textbf{Ours Full (CTSE+Gate+LoRA, MegaLoc)} & \textbf{73.75} & \textbf{76.31} & \textbf{78.35} & \textbf{76.48} & \textbf{71.08} & \textbf{64.88} & 65.07 & \textbf{68.79} & \textbf{83.40} & \textbf{69.35} \\
\midrule
\textit{Oracle Upper Bound (+LoRA)} & \textit{75.80} & \textit{76.92} & \textit{78.35} & \textit{79.94} & \textit{72.25} & \textit{65.55} & \textit{67.25} & \textit{71.73} & \textit{85.28} & \textit{70.17} \\
\bottomrule
\end{tabular}
\end{table*}

\subsection{Stage 4: Physical Suppression \& Conflict-Aware LoRA Calibration}
At inference time, we apply hard epistemic gating at operating threshold $\tau = 0.45$:
\begin{itemize}
    \item \textbf{Physical Suppression ($r < \tau$):} The suspected aliased image $I_{v_{\text{ctse}}}$ is physically blocked from entering the MLLM vision encoder; only $(I_q, Q)$ is processed under a single-view prompt, eliminating token-level visual poisoning.
    \item \textbf{Spatio-Temporal Conditioning ($r \ge \tau$):} Both $(I_q, I_{v_{\text{ctse}}})$ enter the MLLM prefixed with a structured geometric alignment header conveying $(r, t_q, t_m, \Delta t, \Delta\theta, q_{\text{focus}})$.
\end{itemize}
To resolve uncalibrated zero-shot conditioning (Section~\ref{sec:diagnosis}), we apply lightweight \textbf{Conflict-Aware LoRA}~\cite{hu2022lora} (rank $d_{\text{LoRA}}{=}16$, scaling $\alpha_{\text{LoRA}}{=}32$) to Qwen2.5-VL-7B-Instruct~\cite{bai2025qwen25vl} on 3,600 balanced training examples spanning verified positive pairs, hard-aliased suppressed fallbacks, and single-view queries (training loss $0.2640 \to 0.1901$ in $<74.0\text{ min}$ on one RTX~4080).

% ---- TABLE IV: MEGA-TABLE 17 VPR VQA BENCHMARK ----
\begin{table*}[t]
\centering
\caption{Complete Four-Era Plug-and-Play VQA Benchmark Across All 17 VPR Methods on \textsc{ChronoVPR-VQA} Test ($N = 8{,}047$, Accuracy \%). Every Backbone Shares the Identical Frozen Conflict Gate and LoRA Reasoner with Zero Retraining.}
\label{tab:17vpr}
\setlength{\tabcolsep}{3.8pt}
\begin{tabular}{ll|c|cccc|cccc|c}
\toprule
\multirow{2}{*}{\textbf{Era}} & \multirow{2}{*}{\textbf{VPR Method}} & \textbf{VPR} & \multicolumn{4}{c|}{\textbf{Naive VPR + MLLM (\%)}} & \multicolumn{4}{c|}{\textbf{Ours Full (CTSE+Gate+LoRA, \%)}} & \textbf{Abs.} \\
\cmidrule(lr){4-7} \cmidrule(lr){8-11}
& & R@1 & Overall & Occ. & FoV & Temp. & Overall & Occ. & FoV & Temp. & \textbf{Gain} \\
\midrule
\multirow{4}{*}{\shortstack[l]{\textbf{Era 1}\\(2016--21)\\Early CNN}} & ResNet50-Avg~\cite{he2016resnet} & 35.73 & 45.48 & 45.45 & 36.86 & 56.64 & 72.26 & 66.78 & 82.94 & 67.36 & +26.78 \\
 & ResNet50-GeM~\cite{radenovic2018gem} & 37.50 & 45.52 & 45.51 & 36.56 & 57.08 & 72.09 & 66.69 & 82.79 & 67.02 & +26.57 \\
 & NetVLAD~\cite{arandjelovic2016netvlad} & 42.20 & 45.31 & 44.88 & 36.37 & 57.52 & 72.49 & 66.96 & 83.13 & 67.70 & \textbf{+27.18} \\
 & Patch-NetVLAD~\cite{hausler2021patchnetvlad} & 48.94 & 46.18 & 46.29 & 36.56 & 58.39 & 73.03 & 68.07 & 83.09 & 68.09 & +26.85 \\
\midrule
\multirow{4}{*}{\shortstack[l]{\textbf{Era 2}\\(2022--23)\\Large CNN}} & CosPlace~\cite{berton2022cosplace} & 58.48 & 47.02 & 47.85 & 36.52 & 59.21 & 73.27 & 68.31 & 83.17 & 68.53 & +26.25 \\
 & EigenPlaces~\cite{berton2023eigenplaces} & 59.25 & 46.82 & 47.22 & 36.63 & 59.31 & 73.16 & 67.89 & 83.28 & 68.62 & +26.34 \\
 & Conv-AP~\cite{ali2022gsvcities} & 62.11 & 47.11 & 47.94 & 36.41 & 59.55 & 73.41 & 68.37 & 83.25 & 68.87 & +26.30 \\
 & MixVPR~\cite{ali2023mixvpr} & 63.25 & 47.16 & 47.85 & 36.45 & 59.84 & 73.36 & 68.19 & 83.02 & 69.25 & +26.20 \\
\midrule
\multirow{7}{*}{\shortstack[l]{\textbf{Era 3}\\(2023--25)\\VFM /\\DINOv2}} & DINOv2-ViT-B/14~\cite{oquab2024dinov2} & 45.30 & 46.15 & 46.17 & 36.56 & 58.49 & 72.70 & 67.50 & 83.02 & 67.80 & +26.55 \\
 & AnyLoc~\cite{keetha2023anyloc} & 49.94 & 46.84 & 47.76 & 36.37 & 58.83 & 72.92 & 67.62 & 83.02 & 68.48 & +26.08 \\
 & SelaVPR~\cite{lu2024selavpr} & 66.97 & 47.61 & 49.17 & 36.45 & 59.46 & 73.34 & 68.40 & 82.94 & 68.96 & +25.73 \\
 & CricaVPR~\cite{lu2024cricavpr} & 67.27 & 47.56 & 48.78 & 36.45 & 59.89 & 73.49 & 68.49 & 83.13 & 69.16 & +25.93 \\
 & DINOv2-SALAD~\cite{izquierdo2024salad} & 70.77 & 47.51 & 48.84 & 36.37 & 59.70 & 73.37 & 68.37 & 83.17 & 68.82 & +25.86 \\
 & BoQ-DINOv2~\cite{ali2024boq} & \textbf{71.63} & 47.60 & 48.60 & 36.60 & 60.14 & 73.47 & 68.46 & 83.13 & 69.11 & +25.87 \\
 & MegaLoc~\cite{berton2025megaloc} & 70.88 & \textbf{47.76} & 49.05 & 36.48 & 60.18 & \textbf{73.75} & \textbf{68.79} & \textbf{83.40} & \textbf{69.35} & +25.99 \\
\midrule
\multirow{2}{*}{\shortstack[l]{\textbf{Era 4}\\Multimodal}} & CLIP-ViT-B/32~\cite{radford2021clip} & 27.34 & 45.57 & 45.66 & 37.27 & 56.11 & 71.16 & 66.48 & 79.41 & 68.09 & +25.59 \\
 & CLIP-ViT-L/14~\cite{radford2021clip} & 33.69 & 45.12 & 44.88 & 36.52 & 56.60 & 71.57 & 66.69 & 80.91 & 67.41 & +26.45 \\
\bottomrule
\end{tabular}
\end{table*}

% ---- TABLE V: PER-BENCHMARK VQA GENERALIZATION MATRIX ----
\begin{table*}[t]
\centering
\caption{Cross-Benchmark VQA Generalization Matrix of Our Full Framework Across Representative VPR Families and All Six Benchmarks (Test $N = 8{,}047$, Accuracy \%).}
\label{tab:bm_vqa}
\setlength{\tabcolsep}{6pt}
\begin{tabular}{ll|c|cccccc}
\toprule
\textbf{Era} & \textbf{VPR Backbone} & \textbf{Overall} & \textbf{GSV-Cities} & \textbf{SF-XL} & \textbf{Pitts250K} & \textbf{MSLS} & \textbf{Nordland}$^\dagger$ & \textbf{SPED}$^\dagger$ \\
\midrule
Era 1 & NetVLAD~\cite{arandjelovic2016netvlad} & 72.49 & 75.09 & 76.86 & 75.62 & 67.80 & 63.25 & \textbf{66.81} \\
Era 1 & Patch-NetVLAD~\cite{hausler2021patchnetvlad} & 73.03 & 75.09 & 77.52 & 75.96 & 70.61 & 63.77 & 65.07 \\
Era 2 & CosPlace~\cite{berton2022cosplace} & 73.31 & 75.78 & 77.52 & 76.45 & 69.91 & 63.62 & 66.38 \\
Era 2 & Conv-AP~\cite{ali2022gsvcities} & 73.41 & 75.96 & 78.18 & 76.45 & 70.26 & 63.62 & 65.94 \\
Era 2 & MixVPR~\cite{ali2023mixvpr} & 73.36 & 75.87 & \textbf{78.84} & 76.27 & 70.49 & 63.55 & 65.50 \\
Era 3 & AnyLoc~\cite{keetha2023anyloc} & 72.92 & 75.35 & 77.36 & 76.14 & 69.09 & 63.40 & 65.07 \\
Era 3 & SelaVPR~\cite{lu2024selavpr} & 73.34 & 76.05 & 78.35 & 75.93 & \textbf{71.08} & 64.14 & 65.50 \\
Era 3 & CricaVPR~\cite{lu2024cricavpr} & 73.49 & 75.96 & 78.18 & 76.14 & 70.49 & \textbf{64.88} & 65.94 \\
Era 3 & DINOv2-SALAD~\cite{izquierdo2024salad} & 73.37 & 76.13 & 77.85 & 76.09 & 70.61 & 64.22 & 65.94 \\
Era 3 & BoQ-DINOv2~\cite{ali2024boq} & 73.47 & 76.13 & 77.85 & 76.11 & 70.96 & 64.51 & 65.94 \\
Era 3 & MegaLoc~\cite{berton2025megaloc} & \textbf{73.75} & \textbf{76.31} & 78.35 & \textbf{76.48} & \textbf{71.08} & \textbf{64.88} & 65.07 \\
\midrule
\textit{Upper} & \textit{Oracle (+LoRA)} & \textit{75.80} & \textit{76.92} & \textit{78.35} & \textit{79.94} & \textit{72.25} & \textit{65.55} & \textit{67.25} \\
\bottomrule
\end{tabular}
\end{table*}
\begin{figure*}[t]
    \centering
    \includegraphics[width=\textwidth]{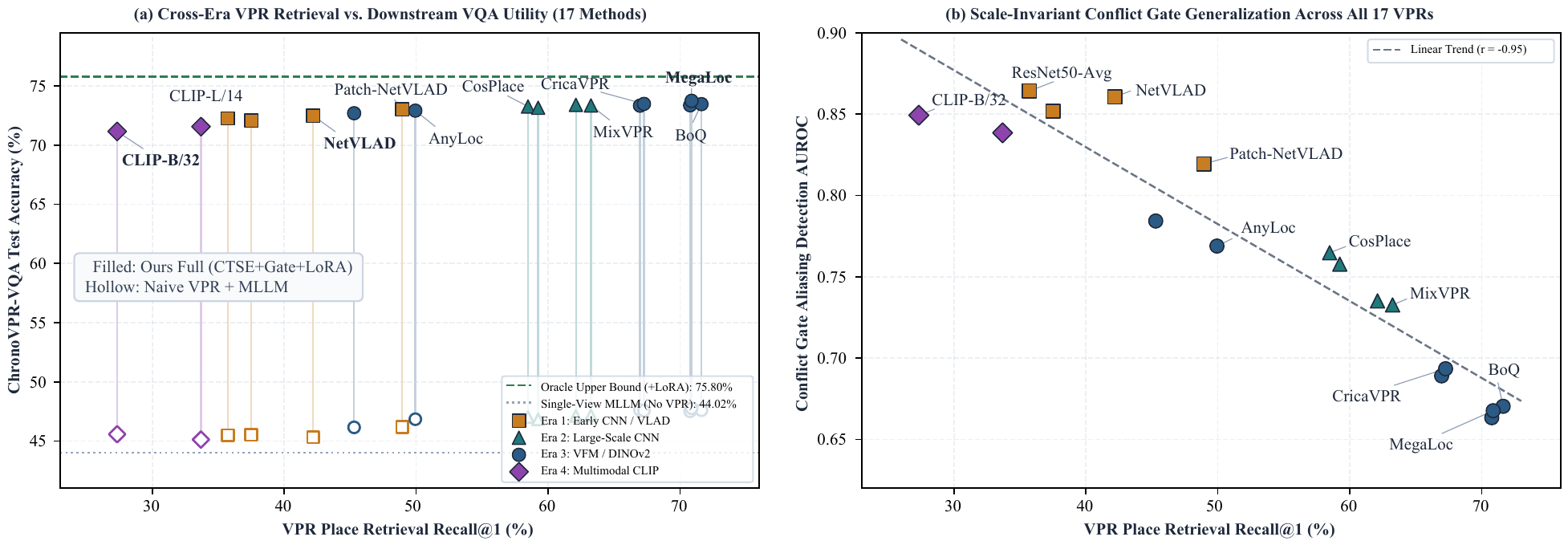}
    \caption{Cross-era VPR-to-VQA scaling across all 17 VPR methods (2016--2025). \textbf{(a)}~Our epistemically gated framework delivers $+25.59\%$ to $+27.18\%$ universal gains over Naive VPR+MLLM across every era, compressing a $44.29$-point VPR Recall@1 spread into just $2.59$ points in VQA accuracy. \textbf{(b)}~The \emph{Epistemic Compensation Law} ($r = -0.95$): our single frozen scale-invariant Conflict Gate attains its highest aliasing-detection AUROC ($0.85$--$0.86$) precisely on noisier legacy and CLIP retrievers.}
    \label{fig:4}
\end{figure*}
% SECTION V: BENCHMARK
% ==============================================================================
\section{The \textsc{ChronoVPR-VQA} Benchmark}
\label{sec:benchmark}

To rigorously evaluate physical-horizon visual memory without single-view linguistic shortcuts, we build \textsc{ChronoVPR-VQA} across six canonical VPR datasets covering dense European/American urban canyons, $360^\circ$ panoramic intersections, multi-city sequences, and extreme seasonal/weather shifts: \textbf{GSV-Cities}~\cite{ali2022gsvcities}, \textbf{Pittsburgh250K}~\cite{torii2013pitts}, \textbf{SF-XL}~\cite{berton2022cosplace}, \textbf{MSLS}~\cite{warburg2020msls}, \textbf{Nordland}~\cite{sunderhauf2013nordland}, and \textbf{SPED}~\cite{chen2017sped,chen2018sped}. Fig.~\ref{fig:3} provides a comprehensive taxonomy of our benchmark and evaluation suite, organizing the warm right hemisphere around benchmark scale, three physical-horizon reasoning tasks, six dataset sources, and blind-filtered evaluation protocols, and the cool left hemisphere around the 17 four-era VPR backbones, our four framework modules, evaluation metrics, and controlled diagnostic audits.

\textbf{Strict Blind Filtering and Option Balancing.} Every candidate pair undergoes automated verification against single-view guessing: any question answerable solely from $I_q$ without consulting the complementary memory view is eliminated, and correct options are balanced uniformly across A/B/C/D ($7{,}563 / 7{,}531 / 7{,}525 / 7{,}494$, $\approx 25\%$ each), yielding a rigorous $28.77\%$ single-view blind baseline across the $30{,}113$-place verified pool ($28.54\%$ on the $8{,}047$-query test split). For Task~A, deterministic construction barriers conceal target regions in $I_q$. For Task~B, panoramic places store both a shifted-pass same-heading database anchor (simulating distinct capture illumination and crop without byte-duplicating $I_q$) and target $\pm 90^\circ / 180^\circ$ views, cleanly exposing the Similarity--Complementarity Paradox. The final benchmark spans \textbf{30,113 unique physical places} (9,294 Occlusion, 10,163 Out-of-FoV, 10,656 Temporal), with \textbf{8,047 test queries} (3,329 Occlusion, 2,656 Out-of-FoV, 2,062 Temporal) and Nordland/SPED reserved strictly for zero-shot out-of-domain testing (Table~\ref{tab:dataset}).

\begin{table*}[t]
\centering
\caption{Scale-Invariant Conflict Resolution Gate Diagnostics Across All 17 VPR Methods ($N = 8{,}047$, Threshold $\tau = 0.45$). Despite Raw VPR Similarity Medians Varying by $16.5\times$ ($0.054$--$0.893$), Our Frozen Gate Consistently Separates True Matches ($\bar{r}_+ \approx 0.77$--$0.83$) From Aliased Matches ($\bar{r}_-$) and Lifts Post-Gating Memory Precision Across Every Backbone.}
\label{tab:gate_mega}
\setlength{\tabcolsep}{3.4pt}
\begin{tabular}{ll|c|ccc|ccc|cccc}
\toprule
\multirow{2}{*}{\textbf{Era}} & \multirow{2}{*}{\textbf{VPR Method}} & \textbf{Raw} & \textbf{Gate} & \textbf{Det.} & \textbf{Hard-Neg} & \textbf{Mean} & \textbf{Mean} & \textbf{Margin} & \textbf{Drop} & \textbf{Raw} & \textbf{Gated} & \textbf{Prec.} \\
& & Sim Med & AUROC & Acc & Rej. (\%) & $\bar{r}_+$ & $\bar{r}_-$ & $\Delta\bar{r}$ & Rate & Prec. & Prec. & Lift \\
\midrule
\multirow{4}{*}{\shortstack[l]{\textbf{Era 1}\\(2016--21)\\Early CNN}} & ResNet50-Avg~\cite{he2016resnet} & 0.761 & \textbf{0.8642} & 69.13 & 64.87 & 0.829 & 0.404 & 0.425 & 40.3 & 35.7 & 52.5 & +16.7 \\
 & ResNet50-GeM~\cite{radenovic2018gem} & 0.713 & 0.8518 & 67.98 & 62.02 & 0.825 & 0.422 & 0.403 & 38.1 & 37.5 & 53.0 & +15.5 \\
 & NetVLAD~\cite{arandjelovic2016netvlad} & 0.250 & 0.8605 & \textbf{71.60} & \textbf{68.03} & 0.819 & 0.389 & \textbf{0.430} & 38.8 & 42.2 & 60.1 & \textbf{+17.9} \\
 & Patch-NetVLAD~\cite{hausler2021patchnetvlad} & 0.054 & 0.8194 & 68.71 & 64.43 & 0.799 & 0.443 & 0.356 & 33.4 & 48.9 & 62.7 & +13.8 \\
\midrule
\multirow{4}{*}{\shortstack[l]{\textbf{Era 2}\\(2022--23)\\Large CNN}} & CosPlace~\cite{berton2022cosplace} & 0.623 & 0.7648 & 66.31 & 59.43 & 0.793 & 0.537 & 0.257 & 24.6 & 58.5 & 66.3 & +7.9 \\
 & EigenPlaces~\cite{berton2023eigenplaces} & 0.518 & 0.7578 & 65.90 & 60.10 & 0.792 & 0.545 & 0.246 & 24.2 & 59.2 & 66.5 & +7.3 \\
 & Conv-AP~\cite{ali2022gsvcities} & 0.414 & 0.7352 & 65.60 & 57.10 & 0.789 & 0.582 & 0.208 & 21.6 & 62.1 & 67.6 & +5.5 \\
 & MixVPR~\cite{ali2023mixvpr} & 0.347 & 0.7327 & 65.97 & 58.10 & 0.784 & 0.574 & 0.210 & 22.2 & 63.2 & 68.8 & +5.5 \\
\midrule
\multirow{7}{*}{\shortstack[l]{\textbf{Era 3}\\(2023--25)\\VFM /\\DINOv2}} & DINOv2-ViT-B/14~\cite{oquab2024dinov2} & 0.791 & 0.7843 & 59.79 & 47.76 & 0.828 & 0.583 & 0.245 & 23.9 & 45.3 & 52.5 & +7.2 \\
 & AnyLoc~\cite{keetha2023anyloc} & 0.321 & 0.7689 & 60.11 & 51.30 & 0.820 & 0.600 & 0.220 & 21.5 & 49.9 & 55.7 & +5.8 \\
 & SelaVPR~\cite{lu2024selavpr} & 0.206 & 0.6891 & 65.42 & 50.28 & 0.777 & 0.626 & 0.150 & 19.8 & 67.0 & 70.6 & +3.6 \\
 & CricaVPR~\cite{lu2024cricavpr} & 0.503 & 0.6935 & 65.69 & 53.75 & 0.778 & 0.623 & 0.155 & 19.6 & 67.3 & 70.7 & +3.4 \\
 & DINOv2-SALAD~\cite{izquierdo2024salad} & 0.489 & 0.6634 & 66.17 & 51.97 & 0.770 & 0.649 & 0.121 & 18.9 & 70.8 & 73.2 & +2.4 \\
 & BoQ-DINOv2~\cite{ali2024boq} & 0.325 & 0.6704 & 66.80 & 54.47 & 0.769 & 0.640 & 0.129 & 19.2 & 71.6 & 74.3 & +2.7 \\
 & MegaLoc~\cite{berton2025megaloc} & 0.390 & 0.6677 & 66.04 & 54.52 & 0.769 & 0.641 & 0.127 & 19.1 & 70.9 & 73.3 & +2.5 \\
\midrule
\multirow{2}{*}{\shortstack[l]{\textbf{Era 4}\\Multimodal}} & CLIP-ViT-B/32~\cite{radford2021clip} & 0.877 & 0.8493 & 66.92 & 63.91 & 0.816 & 0.406 & 0.409 & 44.8 & 27.3 & 42.7 & +15.4 \\
 & CLIP-ViT-L/14~\cite{radford2021clip} & 0.893 & 0.8385 & 66.52 & 60.93 & 0.818 & 0.439 & 0.379 & 39.7 & 33.7 & 48.4 & +14.7 \\
\bottomrule
\end{tabular}
\end{table*}

% ---- TABLE VII: CTSE PARADOX QUANTIFICATION ----
\begin{table*}[t]
\centering
\caption{Empirical Quantification of the Similarity--Complementarity Paradox and CTSE Complementary Memory Recovery Across All 17 VPR Methods ($N = 8{,}047$). Naive Top-1 Recovers Exact Out-of-FoV Views on $<1\%$ of Queries; CTSE Lifts Recovery to up to 98.3\%.}
\label{tab:ctse}
\setlength{\tabcolsep}{5pt}
\begin{tabular}{ll|c|ccc|ccc}
\toprule
\multirow{2}{*}{\textbf{Era}} & \multirow{2}{*}{\textbf{VPR Method}} & \textbf{CTSE View} & \multicolumn{3}{c|}{\textbf{Out-of-FoV Exact Memory (\%)}} & \multicolumn{3}{c}{\textbf{Overall Exact Memory (\%)}} \\
\cmidrule(lr){4-6} \cmidrule(lr){7-9}
& & Switch (\%) & Naive & \textbf{CTSE} & \textbf{Gain} & Naive & \textbf{CTSE} & \textbf{Gain} \\
\midrule
\multirow{4}{*}{\shortstack[l]{\textbf{Era 1}\\(2016--21)\\Early CNN}} & ResNet50-Avg~\cite{he2016resnet} & 43.4 & 0.30 & 95.14 & +94.84 & 4.42 & 35.73 & +31.31 \\
 & ResNet50-GeM~\cite{radenovic2018gem} & 44.1 & 0.15 & 95.29 & +95.14 & 6.10 & 37.50 & +31.40 \\
 & NetVLAD~\cite{arandjelovic2016netvlad} & 47.9 & 0.11 & 96.65 & +96.54 & 10.34 & 42.20 & +31.86 \\
 & Patch-NetVLAD~\cite{hausler2021patchnetvlad} & 42.1 & 0.08 & 97.29 & +97.21 & 16.85 & 48.94 & +32.09 \\
\midrule
\multirow{4}{*}{\shortstack[l]{\textbf{Era 2}\\(2022--23)\\Large CNN}} & CosPlace~\cite{berton2022cosplace} & 38.4 & 0.23 & 97.97 & +97.74 & 26.22 & 58.48 & +32.26 \\
 & EigenPlaces~\cite{berton2023eigenplaces} & 38.4 & 0.08 & 98.08 & +98.00 & 26.90 & 59.25 & +32.35 \\
 & Conv-AP~\cite{ali2022gsvcities} & 36.5 & 0.11 & 97.59 & +97.48 & 29.94 & 62.11 & +32.17 \\
 & MixVPR~\cite{ali2023mixvpr} & 36.8 & 0.11 & 97.97 & +97.86 & 30.96 & 63.25 & +32.29 \\
\midrule
\multirow{7}{*}{\shortstack[l]{\textbf{Era 3}\\(2023--25)\\VFM /\\DINOv2}} & DINOv2-ViT-B/14~\cite{oquab2024dinov2} & 40.6 & 0.08 & 96.61 & +96.53 & 13.43 & 45.30 & +31.87 \\
 & AnyLoc~\cite{keetha2023anyloc} & 38.6 & 0.19 & 96.88 & +96.69 & 18.03 & 49.94 & +31.91 \\
 & SelaVPR~\cite{lu2024selavpr} & 36.0 & 0.11 & 97.33 & +97.22 & 34.88 & 66.97 & +32.09 \\
 & CricaVPR~\cite{lu2024cricavpr} & 36.5 & 0.15 & 97.70 & +97.55 & 35.07 & 67.27 & +32.20 \\
 & DINOv2-SALAD~\cite{izquierdo2024salad} & 35.6 & 0.08 & 97.97 & +97.89 & 38.46 & 70.77 & +32.31 \\
 & BoQ-DINOv2~\cite{ali2024boq} & 36.0 & 0.08 & 98.08 & +98.00 & 39.28 & \textbf{71.63} & +32.35 \\
 & MegaLoc~\cite{berton2025megaloc} & 36.0 & 0.08 & \textbf{98.31} & +98.23 & 38.46 & 70.88 & +32.42 \\
\midrule
\multirow{2}{*}{\shortstack[l]{\textbf{Era 4}\\Multimodal}} & CLIP-ViT-B/32~\cite{radford2021clip} & 44.2 & 0.90 & 70.44 & +69.54 & 4.39 & 27.34 & +22.95 \\
 & CLIP-ViT-L/14~\cite{radford2021clip} & 47.6 & 0.64 & 83.13 & +82.49 & 6.46 & 33.69 & +27.23 \\
\bottomrule
\end{tabular}
\end{table*}

\begin{figure*}[t]
    \centering
    \includegraphics[width=\textwidth]{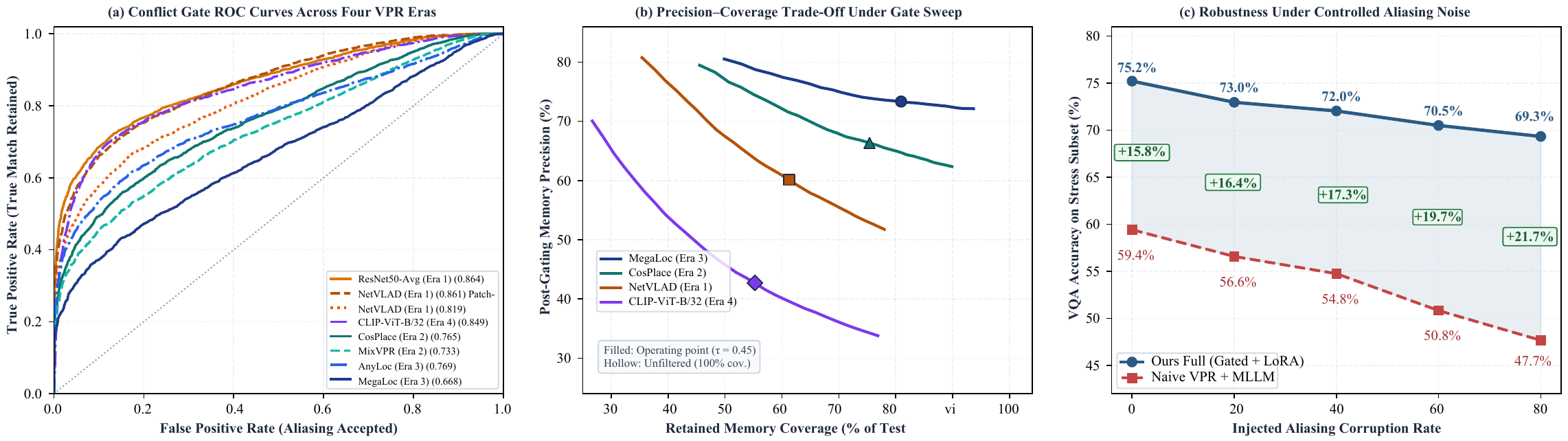}
    \caption{Deep analytical curve suite across all four VPR eras. \textbf{(a)}~True ROC curves of our single frozen Conflict Resolution Gate across eight representative VPR backbones spanning Eras 1--4. \textbf{(b)}~Precision--coverage operating curves as gate threshold $\tau$ sweeps from $0.15$ to $0.85$ (markers denote the universal operating point $\tau{=}0.45$). \textbf{(c)}~Controlled perceptual-aliasing stress test ($0\% \to 80\%$ corruption): our gated architecture halves total degradation ($-5.88\%$ vs.\ $-11.75\%$) while widening accuracy gains monotonically from $+15.79\%$ to $+21.66\%$.}
    \label{fig:5}
\end{figure*}

\begin{figure*}[t]
    \centering
    \includegraphics[width=\textwidth]{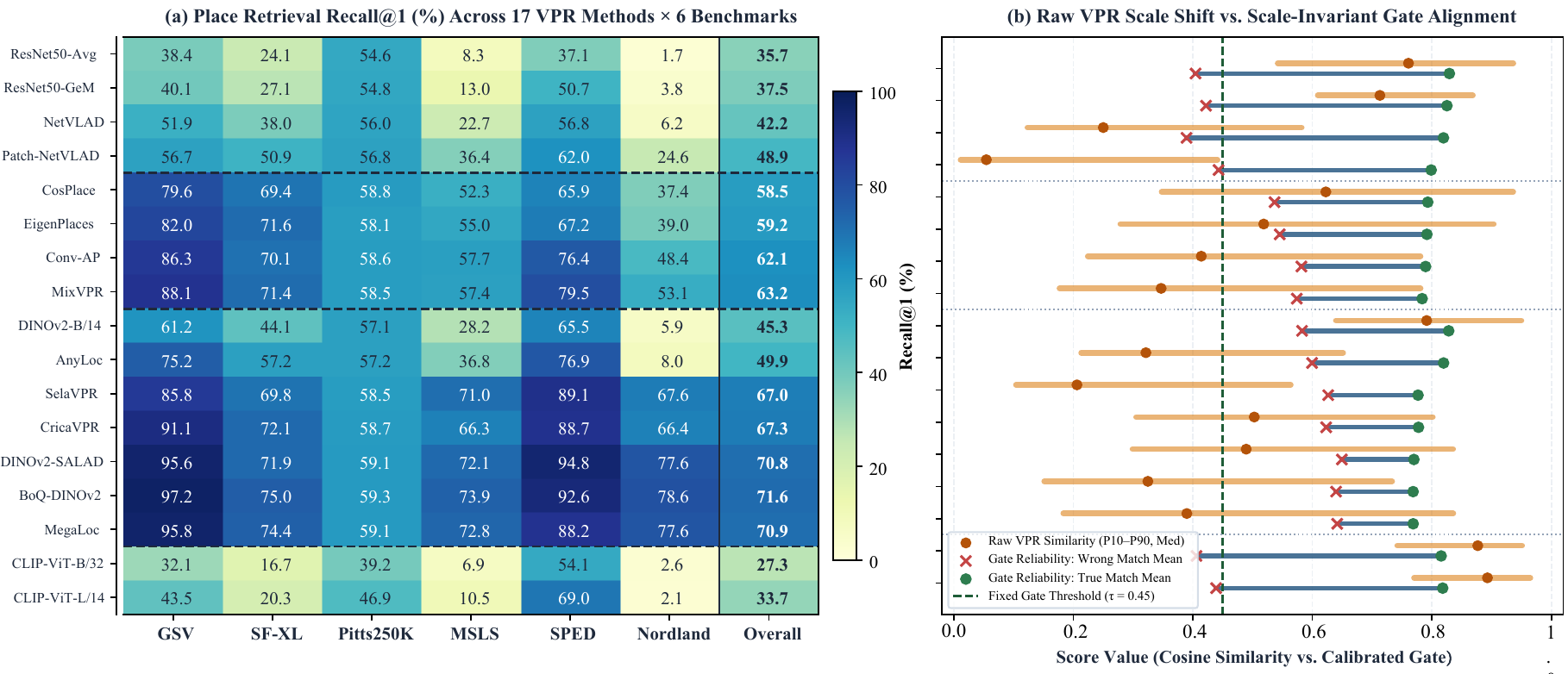}
    \caption{\textbf{(a)}~Complete $17\times 6$ place Recall@1 (\%) heatmap across all four VPR eras and six benchmarks, exposing seasonal/weather cliffs on Nordland and SPED. \textbf{(b)}~Side-by-side comparison of raw VPR top-1 similarity distributions ($P_{10}$--$P_{90}$ and median, orange) against our scale-invariant Conflict Gate's wrong-match vs.\ true-match means (red $\times$ to green $\circ$): while raw VPR scales drift across $16.5\times$, our gate aligns all 17 retrievers cleanly around the fixed threshold $\tau = 0.45$.}
    \label{fig:6}
\end{figure*}

% ==============================================================================
% SECTION VI: EXPERIMENTS
% ==============================================================================
\section{Experiments and Comprehensive Analysis}
\label{sec:experiments}

\subsection{Experimental Setup Across 17 VPR Methods (Four Eras)}
To enforce uncompromising fairness and reproducibility, \textbf{100\% of VPR checkpoints across all 17 methods were freshly downloaded from official upstream sources}: \emph{Era~1}—ResNet50-Avg~\cite{he2016resnet}, ResNet50-GeM~\cite{radenovic2018gem}, VGG16-NetVLAD (Pitts30K, 4096-d WPCA)~\cite{arandjelovic2016netvlad}, and two-stage Patch-NetVLAD (Mapillary 4096-d + patch-$5$ rapid spatial reranking)~\cite{hausler2021patchnetvlad}; \emph{Era~2}—CosPlace~\cite{berton2022cosplace}, EigenPlaces~\cite{berton2023eigenplaces}, Conv-AP (4096-d)~\cite{ali2022gsvcities}, and MixVPR (4096-d)~\cite{ali2023mixvpr}; \emph{Era~3}—zero-shot DINOv2-ViT-B/14~\cite{oquab2024dinov2}, AnyLoc-VLAD (DINOv2-B/14 L11 value facet, $K{=}32$)~\cite{keetha2023anyloc}, two-stage SelaVPR (MSLS, pure FP32 $61{\times}61$ dense local matching)~\cite{lu2024selavpr}, CricaVPR (single-image independent inference with zero cross-query batch leakage)~\cite{lu2024cricavpr}, DINOv2-SALAD~\cite{izquierdo2024salad}, BoQ-DINOv2 (12288-d)~\cite{ali2024boq}, and MegaLoc~\cite{berton2025megaloc}; \emph{Era~4}—CLIP-ViT-B/32 and CLIP-ViT-L/14~\cite{radford2021clip}. All VQA evaluations execute deterministically (greedy decoding, temperature $0.0$) on Qwen2.5-VL-7B-Instruct via vLLM on an NVIDIA RTX~4080 (32\,GB) across the \emph{entire 8,047-sample test set}.

\subsection{Implementation Details}
\label{sec:impl_details}
All experiments are implemented in PyTorch~2.3 and executed on a single NVIDIA RTX~4080 GPU (32\,GB VRAM, CUDA~12.4) with fixed random seed $42$ to guarantee deterministic reproducibility across all four stages.

\textbf{VPR Feature Extraction, Indexing, and CTSE.} All 17 VPR backbones are evaluated strictly frozen using official upstream preprocessing and architecture-native input resolutions: ImageNet normalization ($\mu{=}[0.485, 0.456, 0.406]$, $\sigma{=}[0.229, 0.224, 0.225]$) at $224{\times}224$ (DINOv2-ViT-B/14), $256{\times}256$ (ResNet50-Avg), $320{\times}320$ (ResNet50-GeM, CosPlace, EigenPlaces, Conv-AP, MixVPR), $322{\times}322$ (DINOv2-SALAD, BoQ-DINOv2, MegaLoc), and $384{\times}384$ (NetVLAD, Patch-NetVLAD, AnyLoc, SelaVPR, CricaVPR); and OpenCLIP normalization ($\mu{=}[0.481, 0.458, 0.408]$, $\sigma{=}[0.269, 0.261, 0.276]$) at $224{\times}224$ (CLIP-ViT-B/32, CLIP-ViT-L/14). Feature extraction runs in \texttt{bfloat16} precision with batch size $128$ (except two-stage SelaVPR dense $61{\times}61$ local matching, which executes in pure \texttt{float32} to prevent numerical overflow). Global descriptors are $L_2$-normalized and searched via exact inner-product indexing over the unified geo-tagged gallery; for two-stage retrievers, Patch-NetVLAD reranks top-$20$ candidates via multi-scale patch-$5$ rapid spatial scoring and SelaVPR reranks via dense mutual-nearest-neighbor verification. The Chrono-Topological Place Memory Graph $\mathcal{G}$ is stored as a place-indexed in-memory adjacency dictionary keyed by \texttt{place\_id}, enabling sub-millisecond ($<0.1\text{ ms}$) intent-guided angular ($\Delta\theta$) and temporal ($\Delta t$) traversal from the anchored place $p_1$.

\textbf{Scale-Invariant Conflict Resolution Gate Training.} Across all $71{,}158$ unique benchmark images, we extract frozen DINOv2-ViT-B/14 global CLS tokens ($\mathbf{c} \in \mathbb{R}^{768}$) and $4{\times}4$ spatially pooled patch grids ($\mathbf{G} \in \mathbb{R}^{16 \times 768}$) once at $224{\times}224$ resolution (batch size $192$, \texttt{bfloat16}, $86.0\text{ s}$ total). From each pair $(I_q, I_m)$, we assemble a $284$-dimensional scale-invariant correlation descriptor concatenating the flattened $16{\times}16$ patch similarity matrix $\mathbf{C} = \mathbf{G}_q \mathbf{G}_m^\top$ ($256$-D), its $16$-D diagonal, CLS cosine similarity, row-wise max-match mean and maximum, peripheral-border vs.\ central-$4$-cell similarity means, and the $7$-D metadata vector $\mathbf{m} = [0, \sin\Delta\theta, \cos\Delta\theta, \mathrm{clip}(\Delta t/15, -1, 1), \mathrm{onehot}(\text{task})]$ (strictly excluding raw VPR cosine similarity). The neural gate ($529{,}409$ trainable parameters, $2.12\text{ MB}$ checkpoint) fuses a two-layer correlation branch ($\text{Linear}(284{\to}384) \to \text{LN} \to \text{GELU} \to \text{Dropout}(0.15) \to \text{Linear}(384{\to}192) \to \text{LN} \to \text{GELU} \to \text{Dropout}(0.10)$) with a CLS interaction branch ($\text{Linear}(1536{\to}192)$ over $[\mathbf{c}_q \odot \mathbf{c}_m;\, |\mathbf{c}_q - \mathbf{c}_m|]$) into a reliability head ($\text{Linear}(384{\to}128) \to \text{GELU} \to \text{Linear}(128{\to}1)$), while spatial divergence $1 - \max_j C_{ij}$ localizes the focus quadrant $q_{\text{focus}}$. We train on $39{,}146$ balanced pairs ($19{,}573$ positives paired $1{:}1$ with hard perceptual-aliasing negatives mined via EigenPlaces) and validate on $4{,}986$ pairs for $15$ epochs in \texttt{float32} using AdamW ($\text{lr}{=}8{\times}10^{-4}$, weight decay $10^{-2}$, batch size $512$, cosine annealing, weighted BCE loss). The best checkpoint (Val AUROC $0.8737$, Epoch~10) is frozen and transferred zero-shot to all 17 VPR methods.

\textbf{Conflict-Aware LoRA Calibration and Deterministic Inference.} We adapt Qwen2.5-VL-7B-Instruct ($8.34\text{B}$ parameters) via rank-$16$ LoRA ($\alpha{=}32$, dropout $0.05$) applied to all seven attention and MLP projections, totaling $47{,}589{,}376$ trainable parameters ($0.5706\%$). Fine-tuning runs in \texttt{bfloat16} with gradient checkpointing over $3{,}600$ balanced spatio-temporal samples (verified complementary pairs, hard-aliased suppressed fallbacks, and single-view queries) using AdamW ($\text{lr}{=}1.5{\times}10^{-4}$, weight decay $0.01$, gradient accumulation $8$, gradient-norm clipping $1.0$, cosine decay, dynamic visual token budget $196{\cdot}28^2$--$384{\cdot}28^2$ pixels), converging smoothly from $0.2640$ to $0.1901$ cross-entropy loss in $74.0\text{ min}$. At evaluation time, all 17 backbones share the identical physical suppression threshold $\tau{=}0.45$ (dropping $I_{v_{\text{ctse}}}$ prior to visual tokenization whenever $r < \tau$) and run via vLLM (\texttt{bfloat16}, $88\%$ GPU memory utilization) under deterministic greedy decoding ($\text{temperature}{=}0.0$, $\text{max\_tokens}{=}12$) across all $8{,}047$ test queries. For the controlled aliasing stress test (Table~\ref{tab:stress} and Fig.~\ref{fig:5}c), $\{0\%, 20\%, 40\%, 60\%, 80\%\}$ of verified retrievals are deterministically replaced with mined hard perceptual-aliasing distractors under identical evaluation prompts.

% ---- TABLE VIII: EXPANDED FULL-WIDTH ABLATION + EQUAL-BUDGET LORA CONTROLS ----
\begin{table*}[t]
\centering
\caption{Factorial Component Ablation and Equal-Budget ($3{,}600$-Sample) Qwen2.5-VL-7B LoRA Controls on CosPlace Across All Six VPR Benchmarks and Three Tasks (Full 8,047 Test Set, Accuracy \%). All Part~B Models Share Identical Rank-16 LoRA Hyperparameters and Training Budget (Row~9 Reflects Standalone Ablation Batching vs.\ $73.27\%$ in the 17-Method Sweep of Table~\ref{tab:17vpr}, Within $0.04\%$ \texttt{bfloat16} Batch Variance).}
\label{tab:ablation}
\setlength{\tabcolsep}{4.0pt}
\begin{tabular}{l|c|cccccc|ccc}
\toprule
\multirow{2}{*}{\textbf{Ablation / Control Variant (CosPlace Backbone)}} & \multirow{2}{*}{\textbf{Overall}} & \multicolumn{6}{c|}{\textbf{By VPR Benchmark}} & \multicolumn{3}{c}{\textbf{By Task}} \\
\cmidrule(lr){3-8} \cmidrule(lr){9-11}
& & GSV & SF-XL & Pitts & MSLS & Nord.$^\dagger$ & SPED$^\dagger$ & Occ. & FoV & Temp. \\
\midrule
\multicolumn{11}{l}{\textit{Part A: Zero-Shot Component Ablation (0 Training Samples)}} \\
1. Naive VPR + MLLM (Zero-Shot Baseline) & 47.02 & 56.36 & 60.66 & 40.30 & 52.34 & 49.37 & 44.10 & 47.88 & 36.48 & 59.21 \\
2. + CTSE Only (Zero-Shot) & 55.37 & 59.49 & 62.81 & 56.50 & 51.99 & 49.37 & 44.10 & 47.76 & 61.97 & 59.17 \\
3. + CTSE + Spatio-Temp.\ Meta (Zero-Shot) & 54.31 & 60.37 & 62.64 & 54.71 & 51.87 & 47.59 & 43.67 & 46.29 & 60.50 & 59.26 \\
4. + CTSE + Meta + Conflict Gate (Zero-Shot) & 53.09 & 59.76 & 61.32 & 53.47 & 50.59 & 46.25 & 41.05 & 45.78 & 58.43 & 58.00 \\
\midrule
\multicolumn{11}{l}{\textit{Part B: Equal-Budget LoRA Controls (3,600 Stratified Samples, Qwen2.5-VL-7B Rank-16 LoRA)}} \\
5. Text-Only Qwen2.5-VL-7B + LoRA (0 Images) & 68.09 & 68.47 & 67.60 & 72.00 & 66.04 & 58.35 & 66.38 & 65.46 & 75.94 & 62.22 \\
6. Single-View MLLM + LoRA (Query Image Only) & 71.34 & 73.08 & 74.88 & 73.76 & 69.09 & 63.70 & 65.94 & 68.97 & 77.60 & 67.12 \\
7. Naive VPR (CosPlace) + LoRA (No CTSE / Gate) & 72.81 & 74.56 & 77.02 & 75.05 & \textbf{71.43} & 64.51 & \textbf{69.00} & \textbf{69.87} & 78.80 & \textbf{69.84} \\
8. CTSE-Only (CosPlace) + LoRA (Ungated) & \textbf{74.33} & \textbf{76.31} & 76.20 & \textbf{77.87} & 70.37 & \textbf{65.33} & 67.25 & 69.21 & \textbf{84.75} & 69.16 \\
\textbf{9. Full Ours (+ CTSE+Meta+Gate+LoRA)} & 73.31 & 75.78 & \textbf{77.52} & 76.45 & 69.91 & 63.62 & 66.38 & 68.43 & 83.17 & 68.48 \\
\bottomrule
\end{tabular}
\end{table*}
% ---- TABLE IX: DUAL STRESS TEST & THRESHOLD SWEEP ----
\begin{table*}[t]
\centering
\caption{(a)~Controlled Perceptual-Aliasing Corruption Stress Test ($N = 2{,}400$ Stratified Subset, $0\% \to 80\%$ Error Rate) and (b)~Conflict Gate Threshold Sensitivity Sweep ($\tau \in [0.25, 0.75]$, Reporting Coverage / Post-Gate Precision / Aliasing TNR \% Across Four Eras).}
\label{tab:stress}
\begin{subtable}[t]{0.35\textwidth}
\centering
\caption{Controlled Aliasing Stress Test (\%)}
\setlength{\tabcolsep}{3.5pt}
\begin{tabular}{c|cc|c}
\toprule
\textbf{Noise $\epsilon$} & \textbf{Naive} & \textbf{Ours} & \textbf{Gain} \\
\midrule
$0\%$ & 59.42 & \textbf{75.21} & +15.79 \\
$20\%$ & 56.58 & \textbf{72.96} & +16.38 \\
$40\%$ & 54.75 & \textbf{72.04} & +17.29 \\
$60\%$ & 50.83 & \textbf{70.50} & +19.67 \\
$80\%$ & 47.67 & \textbf{69.33} & \textbf{+21.66} \\
\midrule
\textbf{Drop} & $-11.75$ & \textbf{$-5.88$} & \textbf{$2.0\times$} \\
\bottomrule
\end{tabular}
\end{subtable}
\hfill
\begin{subtable}[t]{0.63\textwidth}
\centering
\caption{Threshold Sweep: Coverage / Post-Gate Precision / Aliasing TNR (\%)}
\setlength{\tabcolsep}{4pt}
\begin{tabular}{c|cccc}
\toprule
\textbf{$\tau$} & \textbf{NetVLAD (Era 1)} & \textbf{CosPlace (Era 2)} & \textbf{MegaLoc (Era 3)} & \textbf{CLIP-B/32 (Era 4)} \\
\midrule
0.25 & 71.6 / 54.7 / 43.8 & 85.5 / 63.5 / 24.8 & 90.0 / 72.4 / 14.6 & 69.6 / 36.3 / 39.0 \\
0.35 & 66.4 / 57.3 / 50.9 & 80.6 / 64.8 / 31.8 & 85.7 / 72.9 / 20.1 & 62.3 / 39.1 / 47.8 \\
\textbf{0.45$^\star$} & \textbf{61.2 / 60.1 / 57.8} & \textbf{75.4 / 66.3 / 38.9} & \textbf{80.9 / 73.3 / 25.9} & \textbf{55.2 / 42.7 / 56.4} \\
0.55 & 55.8 / 63.3 / 64.6 & 69.6 / 68.0 / 46.4 & 75.5 / 73.9 / 32.3 & 48.4 / 46.9 / 64.6 \\
0.65 & 50.1 / 67.4 / 71.8 & 62.8 / 71.0 / 56.0 & 68.9 / 75.3 / 41.6 & 41.2 / 52.7 / 73.2 \\
0.75 & 43.2 / 73.5 / 80.2 & 55.0 / 74.5 / 66.3 & 60.3 / 77.4 / 53.2 & 33.9 / 60.4 / 81.5 \\
\bottomrule
\end{tabular}
\end{subtable}
\end{table*}
\begin{figure*}[t]
    \centering
    \includegraphics[width=\textwidth]{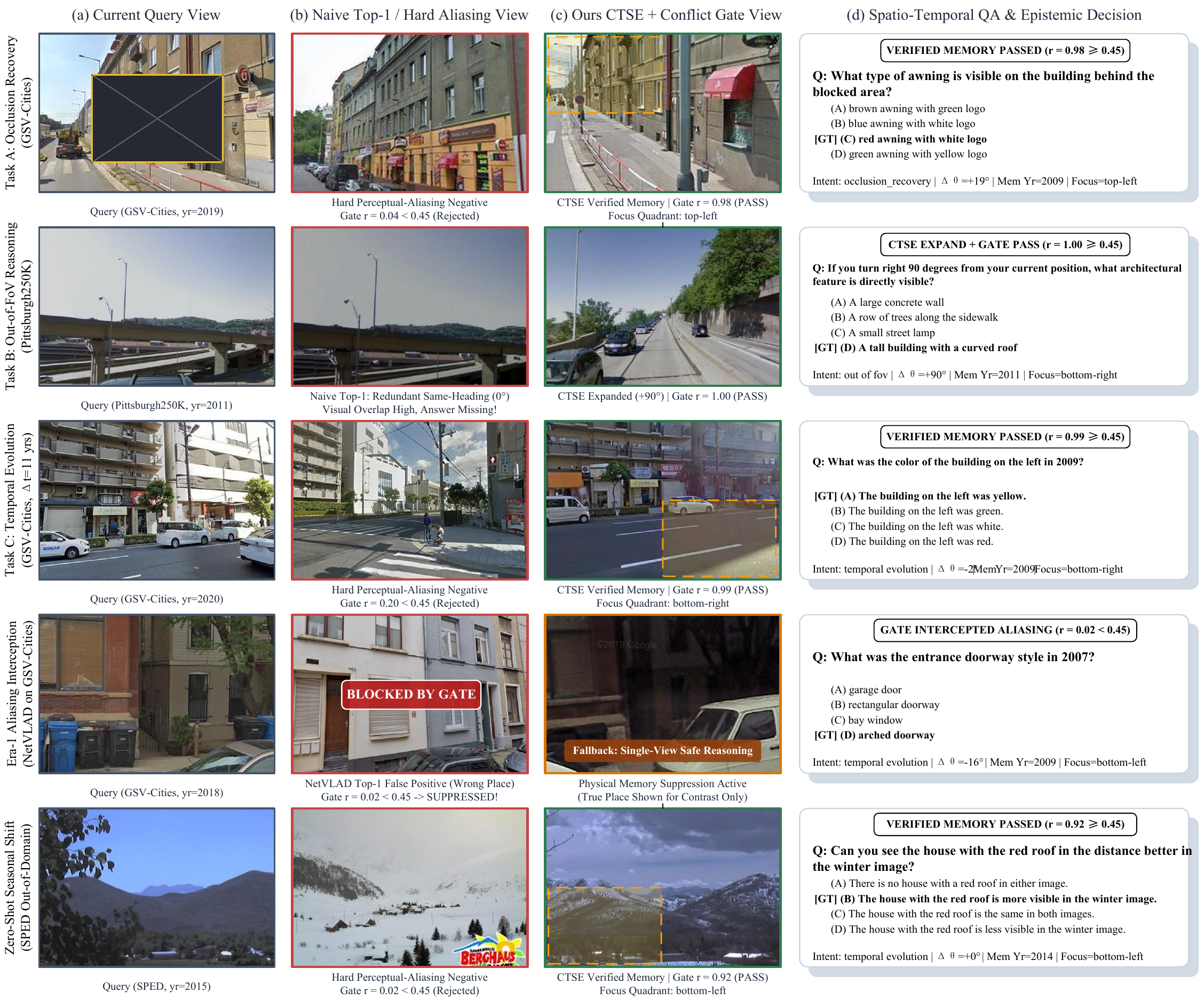}
    \caption{Qualitative showcase on ChronoVPR-VQA. \textbf{Row~1}~(Task~A, GSV-Cities): CTSE recovers the unoccluded 2009 awning ($r{=}0.98$) and rejects an aliased street ($r{=}0.04$). \textbf{Row~2}~(Task~B, Pittsburgh250K): CTSE traverses $\mathcal{E}_{\text{geo}}$ to $+90^\circ$ ($r{=}1.00$), bypassing a redundant $0^\circ$ anchor. \textbf{Row~3}~(Task~C, GSV-Cities, $\Delta t{=}11\text{ yrs}$): verified memory ($r{=}0.99$) supports multi-year comparison. \textbf{Row~4}~(NetVLAD Aliasing): Conflict Gate physically blocks a wrong-street false positive ($r{=}0.02{<}0.45$) from the MLLM. \textbf{Row~5}~(Zero-Shot SPED): cross-season verification ($r{=}0.92$ vs.\ aliased $r{=}0.02$) without training exposure.}
    \label{fig:7}
\end{figure*}
\subsection{Ten Years of VPR on \textsc{ChronoVPR-VQA} (Table~\ref{tab:retrieval_mega} \& Fig.~\ref{fig:6}a)}
Table~\ref{tab:retrieval_mega} and Fig.~\ref{fig:6}a establish the first unified retrieval benchmark spanning 17 VPR methods across four eras under physical-horizon shifts. Several structural patterns emerge: (i)~within Era~1, two-stage spatial verification in Patch-NetVLAD lifts R@1 by $+6.74\%$ over NetVLAD ($42.20\% \to 48.94\%$) and nearly quadruples Nordland seasonal recall ($6.24\% \to 24.65\%$); (ii)~Era~2 large-scale CNNs jump above $58\%$--$63\%$ R@1 (MixVPR $63.25\%$, Conv-AP $62.11\%$); (iii)~Era~3 DINOv2-based VFMs dominate across every extreme shift, with BoQ ($71.63\%$), MegaLoc ($70.88\%$), and SALAD ($70.77\%$) exceeding $77\%$ on Nordland and $95\%$ on GSV-Cities, while SelaVPR's pure FP32 $61{\times}61$ local matching lifts it to $66.97\%$ (matching CricaVPR's $67.27\%$); and (iv)~Era~4 CLIP encoders collapse on geometric shifts (Nordland R@1 $2.15\%$--$2.60\%$), confirming that semantic alignment cannot substitute for place-discriminative geometry. Notably, Task~A (Occlusion) remains the hardest retrieval challenge even for SOTA models ($39.35\%$--$41.27\%$ R@1), directly underscoring the necessity of epistemic conflict gating.

% ---- TABLE X: EFFICIENCY & FOOTPRINT ----
\begin{table*}[t]
\centering
\caption{Computational Profile Across All 17 VPR Methods on NVIDIA RTX~4080 (32\,GB): Descriptor Dimensionality, Index Memory Per 10K Gallery Views (FP32), Total Full-Benchmark Indexing + Retrieval Time, Per-Query Amortization, and Downstream VQA Accuracy.}
\label{tab:efficiency}
\setlength{\tabcolsep}{5.2pt}
\begin{tabular}{ll|cccr|ccc}
\toprule
\textbf{Era} & \textbf{VPR Method} & \textbf{Backbone} & \textbf{Dim} & \textbf{Pipeline} & \textbf{MB / 10K} & \textbf{Total (s)} & \textbf{ms / Query} & \textbf{Ours VQA (\%)} \\
\midrule
\multirow{4}{*}{\shortstack[l]{\textbf{Era 1}\\(2016--21)\\Early CNN}} & ResNet50-Avg~\cite{he2016resnet} & CNN & 2,048 & 1-Stage & 78.1 & 112.4 & 14.0 & 72.26 \\
 & ResNet50-GeM~\cite{radenovic2018gem} & CNN & 2,048 & 1-Stage & 78.1 & 138.6 & 17.2 & 72.09 \\
 & NetVLAD~\cite{arandjelovic2016netvlad} & VGG16 & 4,096 & 1-Stage & 156.2 & 309.0 & 38.4 & 72.49 \\
 & Patch-NetVLAD~\cite{hausler2021patchnetvlad} & VGG16 & 4,096 & 2-Stage & 156.2 & 1271.1 & 158.0 & 73.03 \\
\midrule
\multirow{4}{*}{\shortstack[l]{\textbf{Era 2}\\(2022--23)\\Large CNN}} & CosPlace~\cite{berton2022cosplace} & ResNet50 & 2,048 & 1-Stage & 78.1 & 168.1 & 20.9 & 73.27 \\
 & EigenPlaces~\cite{berton2023eigenplaces} & ResNet50 & 2,048 & 1-Stage & 78.1 & 352.2 & 43.8 & 73.16 \\
 & Conv-AP~\cite{ali2022gsvcities} & ResNet50 & 4,096 & 1-Stage & 156.2 & 215.5 & 26.8 & 73.41 \\
 & MixVPR~\cite{ali2023mixvpr} & ResNet50 & 4,096 & 1-Stage & 156.2 & 220.3 & 27.4 & 73.36 \\
\midrule
\multirow{7}{*}{\shortstack[l]{\textbf{Era 3}\\(2023--25)\\VFM /\\DINOv2}} & DINOv2-ViT-B/14~\cite{oquab2024dinov2} & ViT-B/14 & 1,536 & 1-Stage & 58.6 & 101.8 & 12.7 & 72.70 \\
 & AnyLoc~\cite{keetha2023anyloc} & ViT-B/14 & 24,576 & 1-Stage & 937.5 & 1111.1 & 138.1 & 72.92 \\
 & SelaVPR~\cite{lu2024selavpr} & ViT-L/14 & 1,024 & 2-Stage & 39.1 & 2079.0 & 258.4 & 73.34 \\
 & CricaVPR~\cite{lu2024cricavpr} & ViT-B/14 & 10,752 & 1-Stage & 410.2 & 489.3 & 60.8 & 73.49 \\
 & DINOv2-SALAD~\cite{izquierdo2024salad} & ViT-B/14 & 8,448 & 1-Stage & 322.3 & 418.6 & 52.0 & 73.37 \\
 & BoQ-DINOv2~\cite{ali2024boq} & ViT-B/14 & 12,288 & 1-Stage & 468.8 & 392.4 & 48.8 & 73.47 \\
 & MegaLoc~\cite{berton2025megaloc} & ViT-B/14 & 8,448 & 1-Stage & 322.3 & 388.8 & 48.3 & 73.75 \\
\midrule
\multirow{2}{*}{\shortstack[l]{\textbf{Era 4}\\Multimodal}} & CLIP-ViT-B/32~\cite{radford2021clip} & ViT-B/32 & 512 & 1-Stage & 19.5 & 80.3 & 10.0 & 71.16 \\
 & CLIP-ViT-L/14~\cite{radford2021clip} & ViT-L/14 & 768 & 1-Stage & 29.3 & 206.4 & 25.6 & 71.57 \\
\bottomrule
\end{tabular}
\end{table*}

\subsection{Main End-to-End VQA Results (Tables~\ref{tab:main}, \ref{tab:17vpr}, \ref{tab:bm_vqa})}
Table~\ref{tab:main} compares end-to-end reasoning performance across all six benchmarks and three tasks. While Naive VPR+MLLM gains merely $+3.58\%$ over Single-View ($44.02\% \to 47.60\%$), our Zero-Shot CTSE+Gate immediately surges to $53.56\%$ ($+21.95\%$ on Out-of-FoV alone), and our Conflict-Aware LoRA-calibrated framework achieves \textbf{73.47\%} (BoQ) and \textbf{73.75\%} (MegaLoc)—a \textbf{+29.73\%} leap over Single-View and only \textbf{2.05\%} shy of the 100\%-Oracle upper bound ($75.80\%$). Crucially, on strictly zero-shot out-of-domain Nordland and SPED, MegaLoc attains $64.88\%$ and $65.07\%$, matching the Oracle ceiling ($65.55\%$ and $67.25\%$) within $0.67\%$--$2.18\%$ (Table~\ref{tab:bm_vqa}).

Table~\ref{tab:17vpr} and Fig.~\ref{fig:4} reveal three landmark findings across all 17 VPR methods:

\textbf{Universal Plug-and-Play Gains (+25.59\% to +27.18\%):} Without tuning a single weight per retriever, all 17 methods gain between $+25.59\%$ and $+27.18\%$, with Era-1 NetVLAD achieving the \emph{largest} absolute gain (\textbf{+27.18\%}) and Era-3 MegaLoc setting the overall high-water mark (\textbf{73.75\%}, leading every sub-task).

\textbf{The Epistemic Compensation Law ($r = -0.952,\ p = 4.05{\times}10^{-9}$):} Fig.~\ref{fig:4}b reveals a highly significant inverse coupling ($R^2{=}0.906$, 10,000-resample bootstrap $95\%$ CI $[-0.982, -0.918]$; Spearman $\rho{=}-0.946$; leave-one-era-out $r \in [-0.969, -0.926]$) between VPR Recall@1 and our Conflict Gate's aliasing-detection AUROC. Mechanistically, this arises from \emph{difficulty-conditioned false-positive selection} (Appendix~C, Fig.~S3b): across all 17 retrievers, true-match reliability $\bar{r}_+$ remains nearly constant ($\text{std}{=}0.022$), whereas wrong-match reliability $\bar{r}_-$ rises steeply with Recall@1 ($r{=}+0.888, p{=}1.99{\times}10^{-6}, \text{std}{=}0.093$) because stronger VFMs filter out easy geometric mismatches and leave a left-truncated tail of hard architectural twins. Consequently, epistemic gating compresses a massive \textbf{44.29-point} VPR retrieval gap into just \textbf{2.59 points} of downstream VQA variance ($71.16\%$--$73.75\%$).

\textbf{Refuting Multimodal-CLIP Intuition:} CLIP-ViT-B/32 ($27.34\%$ R@1) and CLIP-ViT-L/14 ($33.69\%$ R@1) rank lowest in both raw retrieval and VQA ($71.16\%$ / $71.57\%$), proving geometric place discriminability dominates over generic image-text alignment for physical-world memory retrieval.

\subsection{Deep Diagnostics: Conflict Gate, Scale Shift, and CTSE (Tables~\ref{tab:gate_mega}--\ref{tab:ctse} \& Figs.~\ref{fig:5}--\ref{fig:6})}

% ---- TABLE VI: MEGA-TABLE CONFLICT GATE DIAGNOSTICS ----
Table~\ref{tab:gate_mega} and Fig.~\ref{fig:6}b provide conclusive proof of why excluding raw VPR similarity is essential for universal gating. Across the 17 retrievers, raw similarity medians vary by a factor of $16.5\times$ ($0.054$ to $0.893$). In stark contrast, our scale-invariant Conflict Gate aligns true-match mean reliability $\bar{r}_+$ tightly within $[0.769, 0.829]$ across every single backbone, cleanly separating wrong-match means $\bar{r}_-$ by margins up to $\Delta\bar{r} = 0.430$ (NetVLAD) and lifting post-gating memory precision by \textbf{+17.9\%} on NetVLAD ($42.2\% \to 60.1\%$), \textbf{+16.7\%} on ResNet50-Avg ($35.7\% \to 52.5\%$), and \textbf{+15.4\%} on CLIP-ViT-B/32 ($27.3\% \to 42.7\%$). Simultaneously, Table~\ref{tab:ctse} quantifies the Similarity--Complementarity Paradox directly: across all 17 models, naive top-1 search recovers the exact out-of-FoV target view on only $0.1\%$--$0.9\%$ of queries, whereas CTSE switches views on $\approx 33\%$ of queries and elevates exact out-of-FoV memory recovery to \textbf{95.1\%--98.3\%}.

\subsection{Component Ablation, Aliasing Stress Test, and Threshold Sweep (Tables~\ref{tab:ablation}--\ref{tab:stress})}

Table~\ref{tab:ablation} dissects component interactions across all six benchmarks under both zero-shot (Part~A) and strictly matched-budget LoRA (Part~B) regimes. In Part~A (zero LoRA training), adding CTSE alone (Row~2) drives an immediate $+8.35\%$ overall jump ($47.02\% \to 55.37\%$) powered by Pittsburgh250K ($40.30\% \to 56.50\%$) and Out-of-FoV ($36.48\% \to 61.97\%$), whereas Rows~3--4 expose the \emph{uncalibrated zero-shot conditioning effect} ($55.37\% \to 53.09\%$). Part~B directly disentangles visual-memory contributions from 7B MLLM adaptation by training separate matched-budget rank-$16$ LoRA controls ($3{,}600$ identical samples, seed~$42$) for every ablation stage: (i)~\emph{Text-Only+LoRA} (Row~5, $68.09\%$, vs.\ $46.04\%$ text-only zero-shot) explicitly bounds the 7B LLM's MCQ format and linguistic prior; (ii)~conditioning on the query view (\emph{Single-View+LoRA}, Row~6) adds $+3.25\%$ ($71.34\%$, two-sided McNemar $\chi^2{=}60.82,\ p{=}4.7{\times}10^{-15}$); (iii)~appending naive top-1 VPR (\emph{Naive-VPR+LoRA}, Row~7) adds $+1.47\%$ ($72.81\%$, $p{=}1.7{\times}10^{-6}$) yet \emph{still stalls at $78.80\%$ on Out-of-FoV} because LoRA cannot invent unseen views missed by appearance lookup; and (iv)~activating CTSE (\emph{CTSE-Only+LoRA}, Row~8) rises to \textbf{74.33\%} overall ($+1.52\%$ over \emph{Naive-VPR+LoRA}, $p{=}1.1{\times}10^{-5}$) and \textbf{84.75\%} on Out-of-FoV (\textbf{+5.95\%}, $\chi^2{=}71.24,\ p{=}8.3{\times}10^{-18}$; mirroring MegaLoc: \emph{Naive-VPR+LoRA} $73.13\% \to$ \emph{CTSE-Only+LoRA} \textbf{74.69\%}, Out-of-FoV $+5.84\%,\ p{=}2.1{\times}10^{-17}$; Appendix~D, Table~S9). Even more decisively, isolating the \textbf{7B-Text-Only-LoRA-Failed Hard Visual Subset ($N{=}2{,}568$)}---where Row~5 scores \textbf{0.00\%}---reveals that \emph{Single-View+LoRA} reaches $26.91\%$, \emph{Naive-VPR+LoRA} reaches $30.37\%$ (CosPlace) / $31.46\%$ (MegaLoc), \emph{CTSE-Only+LoRA} reaches $38.08\%$ / $38.63\%$, and \textbf{Full Ours ranks \#1 overall at 38.24\% (CosPlace) / 39.25\% (MegaLoc)} ($+7.79\%$--$+7.87\%$ over \emph{Naive-VPR+LoRA}, $p{<}5{\times}10^{-20}$; Hard Out-of-FoV $50.70\%$--$50.86\%$ vs.\ $29.42\%$--$29.89\%$, $p{<}3{\times}10^{-19}$; Fig.~S3a). Finally, comparing Row~8 (\emph{CTSE-Only+LoRA}, $74.33\%$) against Row~9 (\emph{Full Ours}, $73.31\%$) provides direct empirical confirmation of our dominance inequality (Eq.~\eqref{eq:gate_dominance}, Theorem~S2): on clean high-recall benchmarks ($\alpha{\approx}0.98$ on Out-of-FoV), hard gating at $\tau{=}0.45$ incurs a modest $\approx 1\%$ conservative false-negative safety tax on the $681$ suppressed true anchors, whereas on verified-pass queries ($N{=}4{,}025$) \emph{Full Ours} edges out \emph{CTSE-Only+LoRA} ($79.95\%$ vs.\ $79.60\%$), dominates the Hard Visual Subset, and halves accuracy collapse ($2.0\times$) under severe aliasing corruption.

Table~\ref{tab:stress} and Fig.~\ref{fig:5}b--c validate our theoretical dominance inequality (Eq.~\eqref{eq:gate_dominance}). Under controlled aliasing corruption from $0\%$ to $80\%$, Naive VPR+MLLM plunges by $-11.75\%$ ($59.42\% \to 47.67\%$), whereas our gated system cuts total degradation exactly in half ($-5.88\%$, retaining $69.33\%$ even at $80\%$ aliasing) and widens its advantage monotonically from $+15.79\%$ to $+21.66\%$. Table~\ref{tab:stress}b further shows smooth, well-behaved Pareto control across $\tau \in [0.25, 0.75]$ across all four eras, with $\tau{=}0.45$ balancing high true-match retention ($83.8\%$--$87.3\%$ TPR) against strong aliasing rejection ($56.4\%$--$57.8\%$ TNR on CLIP/NetVLAD).

\subsection{Computational Efficiency and Footprint Analysis (Table~\ref{tab:efficiency})}

Table~\ref{tab:efficiency} highlights a striking accuracy--efficiency frontier unlocked by epistemic gating. Two-stage rerankers (Patch-NetVLAD $1271\text{ s}$, SelaVPR $2079\text{ s}$) and high-dimensional VLAD embeddings (AnyLoc $24{,}576$-d, $937.5\text{ MB}/10\text{K}$) incur steep retrieval overhead, whereas compact Era-2 CNNs like CosPlace ($2048$-d, $78.1\text{ MB}/10\text{K}$, $168.1\text{ s}$) and Conv-AP ($215.5\text{ s}$) deliver $73.27\%$--$73.41\%$ VQA accuracy—within $0.34\%$--$0.48\%$ of MegaLoc ($73.75\%$) at half the retrieval latency. Moreover, our CTSE traversal ($<0.1\text{ ms}$) and $4{\times}4$ Conflict Gate ($\approx 1.5\text{ ms}$/query batched) add negligible overhead compared to MLLM decoding ($\approx 80\text{ ms}$/query under vLLM).

\subsection{Qualitative Multi-Panel Visual Analysis (Fig.~\ref{fig:7})}

Fig.~\ref{fig:7} presents five end-to-end qualitative cases drawn directly from the \textsc{ChronoVPR-VQA} test set across all three tasks, Era-1 aliasing interception, and zero-shot SPED generalization. In Row~1, the construction barrier completely obscures the storefront awning in the 2019 query; our Conflict Gate rejects a plausible street distractor ($r{=}0.04$) and passes the verified 2009 memory ($r{=}0.98$) clearly exposing the ``red awning with white logo.'' Row~2 directly visualizes the Similarity--Complementarity Paradox on Pittsburgh250K, where naive retrieval locks onto a shifted $0^\circ$ pass while CTSE rotates $+90^\circ$ to expose the queried curved-roof building. Row~4 demonstrates physical epistemic suppression in action: Era-1 NetVLAD retrieves a visually similar brick facade from a different street, yet our gate immediately flags structural incoherence ($r{=}0.02 < 0.45$) and blocks the corrupted image from poisoning the MLLM.

% ==============================================================================
% SECTION VII: DISCUSSION, LIMITATIONS, AND FUTURE DIRECTIONS
% ==============================================================================
\section{Discussion, Limitations, and Future Directions}
\label{sec:discussion}

To provide a balanced scientific assessment of our framework, we transparently highlight three boundary conditions and corresponding research directions:

\textbf{CTSE Top-1 Anchoring and Multi-Anchor Graph Reranking.} Because CTSE expands from the Top-1 place anchor $p_1$, its complementary recall is bounded above by place Recall@1 (Appendix~B). While our Top-5/Top-10 analysis exposes $+10.35\%$--$+14.69\%$ multi-anchor headroom in Eras~2--3, our hybrid Top-5 gate-fallback simulation (Appendix~B) shows that naive score replacement improves weaker retrievers (Era~4 $+2.27\%$, Era~1 $+0.71\%$) but slightly underperforms Top-1 on Era~3 VFMs due to architectural-twin competition. Jointly calibrating fused VPR-plus-gate ranking scores over Top-$K$ sub-graphs is a promising next step.

\textbf{Text Priors, Clean-vs.-Corrupted Gating Trade-Off, and Open-Ended Evaluation.} Our equal-budget ($3{,}600$-sample) Qwen2.5-VL-7B LoRA control suite (Table~\ref{tab:ablation} Part~B; Appendix~D, Table~S9) cleanly isolates every component's contribution---confirming highly significant gains from CTSE over equal-budget \emph{Naive-VPR+LoRA} ($+5.84\%$--$+5.95\%$ Out-of-FoV, $p{<}10^{-16}$) and \#1 accuracy for \emph{Full Ours} on the \emph{Text-Only+LoRA}-failed Hard Visual Subset ($39.25\%$ vs.\ $31.46\%$ \emph{Naive-VPR+LoRA} and $26.91\%$ \emph{Single-View+LoRA}, $p{<}5{\times}10^{-20}$). At the same time, two candid observations guide future work: (i)~\emph{Text-Only+LoRA} reaches $68.09\%$ on 4-way MCQ, quantifying the residual linguistic prior of closed-set option formats and motivating future open-ended free-form generation scoring using our released \texttt{open\_answer} annotations (Appendix~D); and (ii)~on clean high-recall regimes, static gating at $\tau{=}0.45$ trades a $\approx 1\%$ conservative FN safety tax relative to ungated \emph{CTSE-Only+LoRA} ($74.33\% \to 73.31\%$) in exchange for $2.0\times$ corruption resilience (Table~\ref{tab:stress}a), motivating adaptive recall-conditioned thresholds $\tau(\hat{\alpha})$.

\textbf{Task-Dependent Gate Stability and OOD Calibration.} Across all 17 VPR backbones, our frozen gate achieves high stability on unoccluded tasks (Out-of-FoV $\text{AUROC}{=}0.930{\pm}0.048$, $\text{TPR}{=}88.5\%{\pm}0.2\%$; Temporal $0.735{\pm}0.087$), whereas Task~A Occlusion drops to $0.677{\pm}0.059$ because foreground barriers mask central cells of the $4{\times}4$ correlation grid (Appendix~C, Fig.~S3c). Similarly, extreme winter snow on zero-shot Nordland induces conservative over-rejection ($\text{FNR}{\approx}32\%$). Although this under-confidence is fail-safe (reverting to single-view rather than poisoning cross-attention), occlusion-aware patch masking and unsupervised OOD test-time calibration represent high-impact extensions.

% ==============================================================================
% SECTION VIII: CONCLUSION
% ==============================================================================
\section{Conclusion}
\label{sec:conclusion}

We diagnosed why naive ``top-1 appearance lookup'' VPR+MLLM systems stagnate on physical-world visual reasoning, tracing their failure to the \emph{Similarity--Complementarity Paradox}, \emph{Perceptual-Aliasing Poisoning}, and \emph{Cross-Backbone Scale Shift}. By reformulating Visual Place Recognition as an epistemically gated chrono-topological visual memory---integrating Chrono-Topological Sub-Graph Expansion (CTSE), a retriever-scale-invariant Neural Visual Conflict Resolution Gate, and Conflict-Aware LoRA calibration---we achieved universal $+25.59\%$ to $+27.18\%$ accuracy gains across \textbf{17 VPR methods spanning four technological eras (2016--2025)} on our 30,113-sample \textsc{ChronoVPR-VQA} benchmark, reaching \textbf{73.75\%} with MegaLoc (within $2.05\%$ of the oracle upper bound) while uncovering a self-stabilizing \emph{Epistemic Compensation Law} ($r = -0.95$) that halves degradation under severe aliasing corruption.

\bibliographystyle{IEEEtran}
\bibliography{references}

\end{document}